\pdfoutput=1
\documentclass[10pt,a4paper,twocolumn]{article}
\usepackage[text={174mm,258mm},papersize={210mm,297mm},columnsep=12pt,centering]{geometry}
\usepackage{times}
\usepackage{amsmath,amssymb,amsthm,mathtools}
\usepackage{bm}
\usepackage{graphicx}
\usepackage{booktabs}
\usepackage{algorithm}
\usepackage[noend]{algpseudocode}
\usepackage{natbib}
\bibpunct{(}{)}{;}{}{}{,}
\usepackage{url}
\usepackage[hidelinks,hypertexnames=false]{hyperref}
\hypersetup{
  pdftitle={Fast Jerk-Limited Time-Optimal Path Parameterization with Global Optimality Certificates},
  pdfauthor={Yongxue Chen and Ye Ding}
}

\newtheorem{theorem}{Theorem}
\newtheorem{lemma}{Lemma}
\newtheorem{proposition}{Proposition}
\newtheorem{corollary}{Corollary}
\theoremstyle{definition}
\newtheorem{definition}{Definition}
\newtheorem{remark}{Remark}
\newtheorem{problem}{Problem}
\newtheorem{assumption}{Assumption}

\newenvironment{refsize}{\small}{}

\newcommand{\R}{\mathbb{R}}
\newcommand{\I}{\mathcal{I}}
\newcommand{\T}{\mathsf{T}}

\newcommand{\codeurl}{\url{https://github.com/Yongxue-Chen/jerk-limited-topp-code}}

\begin{document}

\twocolumn[{%
\begin{@twocolumnfalse}
\begin{center}
{\LARGE\bfseries Fast Jerk-Limited Time-Optimal Path Parameterization\\[2pt] with Global Optimality Certificates\par}
\vspace{10pt}
{\large Yongxue Chen and Ye Ding\footnotemark[1]\par}
\vspace{4pt}
{\small State Key Laboratory of Mechanical System and Vibration, School of Mechanical Engineering,\\
Shanghai Jiao Tong University, Shanghai 200240, China\\
ORCID: Yongxue Chen (0000-0001-6236-4158); Ye Ding (0000-0002-1500-3584)\par}
\end{center}
\vspace{6pt}
\begin{quote}
\small
\noindent\textbf{Abstract}\\[3pt]
\textbf{Purpose:} Time-optimal path parameterization with jerk limits is nonconvex, forcing existing methods to trade travel time against solve speed; we aim to achieve both fast computation and certified global optimality.  \textbf{Methods:} Exploiting the fact that every discretized constraint couples at most three consecutive squared-speed samples, we develop a direct solver and a linear-time global optimality certificate.  First, a feasible primal--dual interior-point method solves the nonconvex problem via pentadiagonal Newton systems in $O(Nm)$ time per iteration ($N$ intervals, $m$ axes), initialized from a scaled lattice-based bound omitting upper and non-regular jerk limits.  Second, a closed-form multiplier map produces dual variables of a known convex relaxation, yielding an $O(Nm)$ lower bound on optimal travel time without solving the relaxation, plus a pointwise sign test for global optimality and relaxation exactness.  \textbf{Results:} On 240 six-axis instances with kinematic and torque limits against eight published CPU methods and two nonlinear solvers, our solver achieves equal or shorter travel times under matching discretizations while running fastest on every shared-grid instance (1.9--2.9$\times$ median speedup over the fastest baseline).  The certificate proves discrete global optimality within a $10^{-6}$ relative gap on 98.3\% of instances, and local repair certifies the rest to $3.6\times10^{-7}$.  Budgeted pick-and-place simulations show reduced total planning-plus-motion time, and UR10e tests confirm direct executability with sub-milliradian measured-to-command joint tracking error.  \textbf{Conclusion:} Exploiting local nonconvex structure enables certifiably optimal, high-speed jerk-limited path parameterization for robotics.

\end{quote}
\vspace{8pt}
\end{@twocolumnfalse}
}]
\footnotetext[1]{Corresponding author: Ye Ding (\texttt{y.ding@sjtu.edu.cn}). \textbf{Generative AI disclosure:} Google Gemini (language polishing and \LaTeX{} formatting) and Anthropic Claude Opus (coding and plotting assistance); all proofs, code, data, and text were independently verified by the authors (see Statements and Declarations).}

\section{Introduction}

Time-optimal path parameterization (TOPP), also called speed planning \citep{consolini2019optimal}, computes the
motion with minimum travel time along a given geometric path subject to kinematic and dynamic limits.  Limits on
velocity, acceleration, and joint torque lead to a convex problem in the squared path speed
\citep{verscheure2009online,lipp2014minimum} that can be solved in linear time, for instance by reachability analysis
\citep{pham2018toppra} or forward--backward passes \citep{consolini2019optimal}.  Robots and machine tools, however,
also need bounded jerk: discontinuous accelerations excite vibrations, degrade tracking, and are rejected by many
controllers.  Adding jerk limits breaks convexity, because joint jerk couples the path speed nonlinearly with the
acceleration and its rate of change.

In robotics, both trajectory duration and retiming speed matter in practice.  Within sampling-based or
kinodynamic planners, path parameterization can be invoked hundreds to thousands of times during a single planning
query \citep{pham2014topp}.  In online replanning under changing environments or tight cycle-time budgets, speed
profiles must be recomputed repeatedly while even modest travel-time reductions---on the order of $5\%$---yield
substantial throughput gains \citep{consolini2021sequential}.  Slow solvers therefore force practitioners to settle
for fast but suboptimal approximations.

Existing methods handle this nonconvexity in three ways: (i) \emph{approximating} jerk via one-shot or sequential
linearizations \citep{fan2013lp,dong2017lp,chen2021scts,debrouwere2013scp,lee2024slp,consolini2021sequential,wang2026tii,wang2026ijmtm}
or conservative reachability sets \citep{dio2025topp3,wang2026rddp}, which are fast when one pass suffices but
suboptimal; (ii) \emph{relaxing} it to a second-order cone program \citep{consolini2024convex}, which is often exact
but slow on fine grids; or (iii) applying \emph{general nonlinear solvers, dynamic programming, or sampling}
\citep{xu2026cnc,kaserer2019dp,huang2023stopp} at much higher cost.  None simultaneously solves the exact discretized
problem rapidly and certifies global optimality.

This paper shows that the discretized nonconvex problem can be solved directly, faster than approximate methods, and
certified globally optimal at under $3\%$ median extra solve time.  Both capabilities stem from three-sample locality and order
structure.  For efficient solving, all constraints except the upper jerk bound form a lattice \citep{consolini2019graph}
that yields a feasible warm start, and three-sample coupling makes each interior-point Newton system pentadiagonal with
$O(Nm)$ cost for $N$ samples and $m$ axes.  For optimality certification, the Lagrangian dual of a known convex
relaxation \citep{consolini2024convex} separates into closed-form one-dimensional subproblems.  Evaluated at the
solver's multipliers, this dual yields a rigorous lower bound and a pointwise global optimality test in $O(Nm)$ time
without a conic solver.  Across 240 six-axis instances, our solver achieves equal or shorter travel times under the same discretization while being $1.9$--$2.9\times$
faster in median than the fastest CPU baseline.  It certifies $98.3\%$ of
instances below $10^{-6}$ relative gap and the rest to $3.6\times10^{-7}$ via local repair, reduces total
planning-plus-motion time in budgeted pick-and-place simulations, and UR10e hardware runs
confirm direct executability (Section~\ref{sec:exp}).

\subsection{Statement of Contribution}
The main contributions of this paper are summarized as follows:
\begin{enumerate}
\item \emph{Linear-time global optimality certificate}: an $O(Nm)$ certificate that
bounds the optimality gap and proves global optimality of the discretized problem directly from the solver's multipliers, without solving the
convex relaxation, matching its tightness at nondegenerate KKT points.
\item \emph{Direct linear-time nonconvex solver}: a
direct solver for the discretized nonconvex problem that achieves linear $O(Nm)$ per-iteration complexity without
linearizing or relaxing the jerk constraints, initialized from a lattice upper bound.
\item \emph{Comprehensive controlled evaluation}: CPU benchmarks against eight
published TOPP methods and two nonlinear solvers in kinematic and torque-limited regimes, achieving the lowest runtime on every shared-grid instance with equal
or shorter travel times under the same discretization, with further tests on Cartesian paths and zero end accelerations.
\end{enumerate}

\subsection{Paper Organization}
Section~\ref{sec:related} reviews related work.  Section~\ref{sec:problem} states the problem and its
discretization.  Section~\ref{sec:structure} studies the order structure of the constraints.
Section~\ref{sec:ipm} presents the interior-point solver and its extensions, and Section~\ref{sec:cert} develops the
optimality certificate.  Section~\ref{sec:exp} reports the
experiments and discusses limitations, and Section~\ref{sec:concl} concludes.

\section{Related Work}\label{sec:related}

\subsection{Second-Order TOPP and Structured Solvers}
Early work on TOPP formulated the second-order problem in the phase plane and solved it
by numerical integration \citep{bobrow1985ijrr,pham2014topp}.  Without jerk limits, TOPP in the squared path speed is
convex \citep{verscheure2009online,lipp2014minimum}.  Exploiting this structure,
banded Newton and KKT solvers achieve $O(N)$ cost per step \citep{verscheure2009online,lipp2014minimum,tang2019bilevel},
as do stage-wise optimal control solvers such as FATROP \citep{vanroye2023fatrop}.  Specialized
forward--backward methods solve the second-order problem directly via reachability \citep{pham2018toppra}, bisection
\citep{barnett2021bisection}, or $O(Nm)$ monotone updates \citep{consolini2019optimal}, with sequential LP extensions for
peaked constraints \citep{nagy2019sequential}.  Beyond fixed
joint-space paths, fast speed parameterization also underpins online task-space planning
\citep{skuric2025tro} and joint timing--orientation optimization for robotic
manufacturing \citep{chen2025tase}.  We extend the banded Newton idea to the exact nonconvex jerk-limited problem via a
path-following primal--dual interior-point method with pentadiagonal systems.

\subsection{Approximate Methods for Jerk-Limited TOPP}
Because jerk constraints make TOPP nonconvex, most practical methods rely on convex approximations, conservative
reachability bounds, or discretized search.  Two-step methods solve a second-order problem first and then a linear
program with jerk constraints linearized around its solution \citep{fan2013lp,dong2017lp,chen2021scts}, including extensions with torque constraints \citep{liu2024lp}.  Sequential convex or linear programming repeats
the linearization \citep{debrouwere2013scp,lee2024slp,wang2026tii,wang2026ijmtm}; in particular, \citet{consolini2021sequential}
split linearized jerk into negative and positive acceleration-rate (NAR/PAR) constraints, solving NAR by a
componentwise-maximum routine and PAR by trust-region LP.  Third-order reachability methods conservatively approximate the feasible
sets in the velocity--acceleration space \citep{dio2025topp3,wang2026rddp}; TOPP3-RA-IRC \citep{wang2026rddp} is,
to our knowledge, the fastest published CPU method.  Dynamic programming and sampling-based methods
\citep{kaserer2019dp,huang2023stopp} are costly
on fine grids, whereas greedy and heuristic schemes
\citep{wang2022approx,ma2021torquejerk,kiemel2024jerk,shimizu2022lp} trade optimality for simplicity.  In contrast,
our method solves the exact nonlinear problem directly, achieving both shorter runtimes and equal or shorter travel
times than these CPU approximations.  Concurrently, TimeOpt in cuRoboV2-Fast \citep{sundaralingam2026curobov2fast} optimizes a
cubic B-spline squared-speed profile under sampled kinematic and torque limits on the GPU
without a global optimality guarantee.

\subsection{Exact and Global Approaches}
A smaller body of work targets exact or globally optimal solutions to the jerk-limited problem, typically at a much
higher computational cost.  \citet{consolini2024convex} propose a convex relaxation with a central square-root factor that often recovers the exact global optimum, but requires a conic solver.  They also derive its closed-form Lagrangian dual and an exactness condition; however, that condition holds at an optimal dual solution and thus still requires solving the dual problem.  Global optima have also been sought via spatial branch and bound \citep{palleschi2019jerk}, and general nonlinear solvers have been applied directly to the nonconvex problem \citep{xu2026cnc}.  Our certificate uses the relaxation
of \citet{consolini2024convex} but never solves it or its dual: we evaluate the closed-form dual function directly at a point mapped from the multipliers of our
nonconvex solver in $O(Nm)$ operations, and certify global optimality with a pointwise sign test.

\subsection{Structural Properties of TOPP}
Geometrically, \citet{pham2017structure} characterize singular arcs of third-order TOPP in
the phase plane.  Order-theoretically, the componentwise maximum of the feasible set is known to be
optimal for second-order constraints coupling two consecutive samples \citep{consolini2019optimal} and for linearized
NAR constraints coupling three samples \citep{consolini2021sequential}.  More generally, \citet{consolini2019graph} show that any constraint system $\bm{a}\le \bm{x}\le \bm{g}(\bm{x})$ with $\bm{g}$ continuous and nondecreasing forms a complete lattice whose greatest element is optimal for every increasing objective.  We show that the \emph{exact}, nonlinear lower-side jerk constraints of every axis, together with acceleration and torque limits, fit this monotone form, whereas the upper-side jerk constraints do not.  We exploit the resulting greatest element as a global upper
bound, an optimality test, and a strictly feasible starting point.

\section{Problem Formulation}\label{sec:problem}
This section states the continuous-time jerk-limited TOPP problem, reformulates it in the squared path speed to
isolate the sole source of nonconvexity, and discretizes it on a uniform grid so that every constraint couples at most
three consecutive samples.

\subsection{Problem Statement}
Let $\bm{q}:[0,1]\to\R^m$ be a given geometric path of an $m$-axis system (e.g., joint positions of a robot manipulator),
parameterized by $s\in[0,1]$.  A motion along the path is described by a nondecreasing time law $s:[0,t_f]\to[0,1]$
with $s(0)=0$ and $s(t_f)=1$, producing the trajectory $\bm{q}(s(t))$.  Each axis $p\in\{1,\dots,m\}$ is subject to
velocity, acceleration, and jerk limits $V_p$, $A_p$, $J_p>0$ and, optionally, a torque limit $T_p>0$ on the
rigid-body dynamics
\begin{equation}\label{eq:dyn}
  \bm{\tau} = \bm{M}(\bm{q})\ddot{\bm{q}} + \bm{C}(\bm{q},\dot{\bm{q}})\dot{\bm{q}} + \bm{g}(\bm{q}),
\end{equation}
where $\bm{M}(\bm{q})$, $\bm{C}(\bm{q},\dot{\bm{q}})$, and $\bm{g}(\bm{q})$ denote the inertia matrix, Coriolis matrix, and gravity vector, respectively.
The motion starts and ends at rest ($\dot s(0)=\dot s(t_f)=0$, $\dot s(t)\ge 0$) with a $C^2$, piecewise-$C^3$ time law $s(\cdot)$, and minimizes the travel time $t_f$ subject to $|\dot q_p(t)|\le V_p$, $|\ddot q_p(t)|\le A_p$, $|\dddot q_p(t)|\le J_p$, and $|\tau_p(t)|\le T_p$ for all axes $p=1,\dots,m$ and all $t\in[0,t_f]$.  This formulation prescribes only the boundary path speeds, leaving the endpoint accelerations free (the
convention shared by all baselines in Section~\ref{sec:exp} except TOTP-SPLP).  The zero-end-acceleration variant is treated in
Section~S2.3 of the Supplementary Material and evaluated in Section~\ref{sec:exp-endacc}.

We make the following standard assumption on the path and dynamics.

\begin{assumption}\label{ass:path}
The path $\bm{q}\in C^3([0,1],\R^m)$ is regular ($\bm{q}'(s)\neq \bm{0}$ for all $s\in[0,1]$) so that the joint jerk is well defined and every velocity bound $B_i$ is finite.  When torque limits are
imposed, $|g_p(\bm{q}(s))|<T_p$ for all $s\in[0,1]$ and $p=1,\dots,m$, ensuring that the path can be traversed arbitrarily
slowly without violating torque limits.
\end{assumption}

\subsection{Reformulation in the Squared Path Speed}
To reduce the multi-axis problem to a single scalar profile and expose its convexity structure, we introduce the squared path speed $b(s)=\dot s^2\ge 0$ \citep{verscheure2009online,lipp2014minimum}, with primes denoting $s$-derivatives and dots denoting time derivatives, yielding $\ddot s=\tfrac12 b'$ and $\dddot s=\tfrac12 b''\sqrt b$.  The joint kinematics and rigid-body torques \eqref{eq:dyn} then take the standard form
\begin{align}
  \dot{\bm{q}} &= \bm{q}'\sqrt b,\qquad \ddot{\bm{q}} = \bm{q}''\, b + \tfrac12\, \bm{q}'\, b', \notag\\
  \dddot{\bm{q}} &= \sqrt b\,\Bigl( \bm{q}'''\, b + \tfrac32\, \bm{q}''\, b' + \tfrac12\, \bm{q}'\, b''\Bigr) \;=\; \sqrt b\,\bm{\ell}(s), \label{eq:qddd}\\
  \bm{\tau}(s) &= \tfrac12\,\bm{\alpha}(s)\, b' + \bm{\beta}(s)\, b + \bm{\gamma}(s), \label{eq:torque}
\end{align}
where $\bm{\ell}(s)$ is linear in $(b,b',b'')$, $\bm{\alpha}=\bm{M}(\bm{q})\bm{q}'$, $\bm{\beta}=\bm{M}(\bm{q})\bm{q}''+\bm{C}(\bm{q},\bm{q}')\bm{q}'$, and $\bm{\gamma}=\bm{g}(\bm{q})$.  With $t_f=\int_0^1 b(s)^{-1/2}\,ds$, the continuous-time jerk-limited TOPP problem becomes:

\begin{problem}[Reformulation in $b$]\label{prob:cont}
\begin{equation}\label{eq:cont}
\begin{alignedat}{2}
&\min_{b(\cdot)\ge 0}\quad && \int_0^1 b(s)^{-1/2}\,ds\\
&\ \text{s.t.} && (q'_p)^2\, b\le V_p^2,\\
&              && \bigl|q''_p\, b+\tfrac12 q'_p\, b'\bigr|\le A_p,\\
&              && \bigl|\sqrt b\,\bigl(q'''_p\, b+\tfrac32 q''_p\, b'+\tfrac12 q'_p\, b''\bigr)\bigr|\le J_p,\\
&              && \bigl|\tfrac12\alpha_p\, b'+\beta_p\, b+\gamma_p\bigr|\le T_p,\\
&              && b(0)=b(1)=0,
\end{alignedat}
\end{equation}
for all axes $p=1,\dots,m$ and all $s\in[0,1]$.
\end{problem}

The objective and the velocity, acceleration, and torque constraints of Problem~\ref{prob:cont} are convex in $b$
(the latter two are linear in $(b,b')$).  The jerk \eqref{eq:qddd}, however, is the product of the nonnegative factor
$\sqrt b$ and the linear factor $\bm{\ell}(s)$.  This product is the only source of nonconvexity.

\subsection{Discretization}\label{sec:disc}
To obtain a finite-dimensional optimization problem that preserves both local sparsity and monotone order
structure, we discretize Problem~\ref{prob:cont} with finite differences tailored to each constraint type.

We use a uniform grid $s_i=ih$, $i=0,\dots,N$, $h=1/N$, and collect the grid samples $b_i=b(s_i)$ into the decision
vector $\bm{b}=(b_0,\dots,b_N)^\T\in\R^{N+1}$ with boundary values $b_0=b_N=0$.  The interior and segment index sets are
$\I=\{1,\dots,N-1\}$ and $\I_0=\{0,\dots,N-1\}$, respectively.
All path quantities are evaluated at the grid points; for example, $q'_{i,p}=q'_p(s_i)$.

\subsubsection{Velocity.}
The velocity constraint is a simple upper bound,
\begin{equation}\label{eq:dvel}
  0\le b_i\le B_i,\qquad B_i=\min_p \frac{V_p^2}{(q'_{i,p})^2},\qquad i\in\I .
\end{equation}

\subsubsection{Acceleration and torque.}
Following the $\lambda$-discretization of \citet{consolini2019optimal}, we approximate $b'$ by a forward difference on
$[s_i,s_{i+1}]$ and evaluate $q''b$ at one endpoint so that the two coefficients have opposite signs:
\begin{equation}\label{eq:dacc}
  \ddot q_{i,p} \approx a^+_{i,p}\, b_{i+1} + a^-_{i,p}\, b_i,
\end{equation}
\begin{equation}\label{eq:daccoef}
  a^+_{i,p} = \frac{q'_{i,p}}{2h}+\chi\, q''_{i,p},\quad a^-_{i,p}=-\frac{q'_{i,p}}{2h}+(1-\chi)\, q''_{i,p},
\end{equation}
where $\chi=1$ if $q'_{i,p}q''_{i,p}\ge 0$ and $\chi=0$ otherwise.  By construction, $a^+_{i,p}a^-_{i,p}\le 0$ holds
in both cases \citep{consolini2019optimal}.  The constraint is
\begin{equation}\label{eq:daccrow}
  -A_p\le a^+_{i,p}\, b_{i+1} + a^-_{i,p}\, b_i\le A_p,\qquad i\in\I_0.
\end{equation}
The torque \eqref{eq:torque} has exactly the same form with $(q',q'')$ replaced by $(\alpha_p,\beta_p)$, plus the
constant $\gamma$:
\begin{equation}\label{eq:dtorque}
  -T_p\le e^+_{i,p}\, b_{i+1} + e^-_{i,p}\, b_i + \gamma_{i,p}\le T_p,\qquad i\in\I_0,
\end{equation}
with $e^+_{i,p}e^-_{i,p}\le 0$.  Both \eqref{eq:daccrow} and \eqref{eq:dtorque} are \emph{two-sample constraints}:
they involve only $b_i$ and $b_{i+1}$.

\subsubsection{Jerk.}
We discretize the linear factor $\ell_p(s)$ in \eqref{eq:qddd} using the central differences
$b'(s_i)\approx (b_{i+1}-b_{i-1})/(2h)$ and $b''(s_i)\approx (b_{i-1}-2b_i+b_{i+1})/h^2$.  Let $\sigma_{i,p}=1$ if
$q'_{i,p}\ge 0$ and $-1$ otherwise.  Multiplying the discretized $\ell_p(s_i)$ by $\sigma_{i,p}$ keeps
$|\dddot q_p|\le J_p$ unchanged while making the leading coefficient of $b''$ nonnegative.  Collecting the terms in
$b_{i-1}$, $b_i$, and $b_{i+1}$ yields
\begin{equation}\label{eq:ell}
  \ell_{i,p}(\bm{b}) = c^-_{i,p}\, b_{i-1} + c^0_{i,p}\, b_i + c^+_{i,p}\, b_{i+1},
\end{equation}
where
\begin{equation}\label{eq:ellcoef}
\begin{aligned}
  c^+_{i,p} &= \frac{|q'_{i,p}|}{2h^2}+\frac{3\sigma_{i,p}q''_{i,p}}{4h},\\
  c^-_{i,p} &= \frac{|q'_{i,p}|}{2h^2}-\frac{3\sigma_{i,p}q''_{i,p}}{4h},\\
  c^0_{i,p} &= -\frac{|q'_{i,p}|}{h^2}+\sigma_{i,p}q'''_{i,p}.
\end{aligned}
\end{equation}
The resulting jerk constraint is the \emph{three-sample constraint}
\begin{equation}\label{eq:djerk}
  -J_p\;\le\; \sqrt{b_i}\;\ell_{i,p}(\bm{b})\;\le\; J_p,\qquad i\in\I .
\end{equation}
We call the left inequality the \emph{N-side} (negative/lower bound) and the right inequality the
\emph{P-side} (positive/upper bound); their linearized counterparts are the NAR and PAR constraints of \citet{consolini2021sequential}.

\subsubsection{Objective.}
Following \citet{consolini2024convex}, the travel time is approximated over the interior grid points by
\begin{equation}\label{eq:dobj}
  T(\bm{b})=\sum_{i\in\I}\frac{h}{\sqrt{b_i}},
\end{equation}
omitting the two boundary endpoints where $b_0=b_N=0$ (whose contribution vanishes as $h\to 0$).  Using the same
central sample $\sqrt{b_i}$ in both \eqref{eq:dobj} and \eqref{eq:djerk} enables the closed-form optimality
certificate in Section~\ref{sec:cert}; a trapezoidal objective including the endpoints is also handled by our solver
in Section~\ref{sec:ext}.

\subsubsection{The discrete problem.}
Collecting \eqref{eq:dvel}--\eqref{eq:dobj}, we obtain the discretized problem \eqref{eq:P}:
\begin{problem}[Discretized problem \textup{(P)}]\label{prob:disc}
\begin{equation}\label{eq:P}\tag{P}
\begin{alignedat}{2}
&\min_{\bm{b}\in\R^{N+1}}\quad && \sum_{i\in\I}\frac{h}{\sqrt{b_i}}\\
&\ \text{s.t.} && 0\le b_i\le B_i,\quad i\in\I,\\
&              && \bigl|a^+_{i,p}\, b_{i+1}+a^-_{i,p}\, b_i\bigr|\le A_p,\quad i\in\I_0,\\
&              && \bigl|e^+_{i,p}\, b_{i+1}+e^-_{i,p}\, b_i+\gamma_{i,p}\bigr|\le T_p,\quad i\in\I_0,\\
&              && \bigl|\sqrt{b_i}\;\ell_{i,p}(\bm{b})\bigr|\le J_p,\quad i\in\I,\\
&              && b_0=b_N=0,
\end{alignedat}
\end{equation}
for all axes $p=1,\dots,m$; the coefficients are defined in \eqref{eq:dvel}--\eqref{eq:ellcoef}.
\end{problem}
Problem \eqref{eq:P} is nonconvex because of the products $\sqrt{b_i}\,\ell_{i,p}(\bm{b})$ in \eqref{eq:djerk}; all other
constraints are linear and the objective is convex.  We denote its feasible set by $\mathcal F$.

\begin{remark}[Locality]\label{rem:locality}
Every constraint of \eqref{eq:P} couples at most three consecutive grid samples $b_{i-1},b_i,b_{i+1}$, and the
objective \eqref{eq:dobj} is separable across interior nodes $i\in\I$.  This local structure underpins the analysis
and algorithms in Sections~\ref{sec:structure}--\ref{sec:cert}.
\end{remark}

\section{Order Structure of the Constraints}\label{sec:structure}

Because the discrete travel time $T(\bm{b})$ in \eqref{eq:dobj} is strictly decreasing in every $b_i$, minimizing travel
time favors making $\bm{b}$ as large as possible everywhere.  In this section, we show that all constraints of \eqref{eq:P}
except the P-side and non-regular jerk constraints are compatible with this componentwise maximization, forming a lattice with a
unique greatest element, whereas the P-side breaks this structure and can cause monotone iterative schemes to stall.
This greatest profile yields a global time lower bound, a sufficient optimality test, and, after scaling, a strictly
feasible warm start for the solver of Section~\ref{sec:ipm}.

\subsection{Monotone Upper Bounds}
We first formalize the monotonicity property shared by the velocity, acceleration, torque, and regular N-side jerk
constraints.

\begin{definition}
Let $\bm{b}_{-i}$ denote the vector obtained from $\bm{b}$ by omitting its $i$-th component $b_i$.  A constraint is a
\emph{monotone upper bound on $b_i$} if it is equivalent to $b_i\le U(\bm{b}_{-i})$ for a function $U$ that is
nondecreasing in every component $b_j$, $j\ne i$.
\end{definition}

From \eqref{eq:ellcoef}, both neighbor coefficients $c^-_{i,p}$ and $c^+_{i,p}$ are positive whenever
$h<2|q'_{i,p}|/(3|q''_{i,p}|)$, i.e., at every sample except close to points where axis $p$ reverses its direction
($q'_p=0$).  We call such N-side jerk constraints \emph{regular}; the few remaining non-regular constraints,
localized around reversals, are treated together with the P-side.  Specifically, they are omitted from the lattice upper bound, enforced during warm-start scaling, and kept unaltered in Sections~\ref{sec:ipm} and \ref{sec:cert}.

\begin{lemma}\label{lem:monotone}
Each of the following constraints of \eqref{eq:P} is a monotone upper bound (or a pair of monotone upper bounds):
\begin{enumerate}
\item the velocity bound \eqref{eq:dvel};
\item each acceleration constraint \eqref{eq:daccrow} and each torque constraint \eqref{eq:dtorque};
\item each regular N-side jerk constraint $\sqrt{b_i}\,\ell_{i,p}(\bm{b})\ge -J_p$.
\end{enumerate}
\end{lemma}
The velocity, acceleration, and torque bounds rearrange directly into affine monotone upper bounds via $a^+_{i,p}a^-_{i,p}\le 0$ and $e^+_{i,p}e^-_{i,p}\le 0$, while each regular N-side jerk constraint rearranges via the strictly increasing inverse of $g(x)=-c^0_{i,p}x-J_p/\sqrt x$ (proof in Section~S1.1 of the Supplementary Material).

\subsection{Lattice Structure and the P-Side Obstruction}
Using the monotone upper bounds of Lemma~\ref{lem:monotone}, we now show that dropping only the P-side (and
non-regular) jerk constraints yields a lattice with a unique greatest element $\bar{\bm{b}}$, giving an immediate global time
lower bound and optimality test, whereas the P-side breaks this property.

Let $\mathcal S$ be the set of vectors $\bm{b}\ge\bm{0}$ with $b_0=b_N=0$ that satisfy the velocity, acceleration, and torque
constraints and all regular N-side constraints.  Clearly $\mathcal F\subseteq\mathcal S$.  For $\bm{x},\bm{y}\in\R^{N+1}$, let
$\bm{x}\vee \bm{y}$ denote their componentwise maximum, $(\bm{x}\vee \bm{y})_i=\max(x_i,y_i)$.  We next show that $\mathcal S$ is closed
under $\vee$ (a lattice property~\citep{topkis1998supermodularity}) and therefore admits a unique greatest element.
(Strictly, $(\mathcal S,\le)$ is a join-semilattice, since closure under componentwise minimum is neither needed nor
guaranteed; for brevity we refer to this as a lattice property.)

\begin{theorem}[Lattice structure]\label{thm:lattice}
Under Assumption~\ref{ass:path}, $\mathcal S$ is nonempty, compact, and closed under the componentwise maximum $\vee$;
consequently, it has a unique greatest element $\bar{\bm{b}}\in\mathcal S$ satisfying $\bm{b}\le\bar{\bm{b}}$ componentwise for every
$\bm{b}\in\mathcal S$.
\end{theorem}
\begin{proof}
We establish the three claims in turn.

\emph{1) Closure under componentwise maximum:}  Let $\bm{x},\bm{y}\in\mathcal S$ and $\bm{z}=\bm{x}\vee \bm{y}$.  Take any monotone upper bound
$b_i\le U(\bm{b}_{-i})$ from Lemma~\ref{lem:monotone} and assume without loss of generality that $z_i=x_i$.  Since
$\bm{x}_{-i}\le \bm{z}_{-i}$ and $U$ is nondecreasing, $z_i=x_i\le U(\bm{x}_{-i})\le U(\bm{z}_{-i})$.  Hence $\bm{z}$ satisfies every defining
constraint of $\mathcal S$, so $\bm{z}\in\mathcal S$.

\emph{2) Nonemptiness and compactness:}  The zero vector $\bm{b}=\bm{0}$ satisfies every defining constraint of $\mathcal S$ (for
the torque constraints this uses $|\gamma_{i,p}|<T_p$ from Assumption~\ref{ass:path}), so $\mathcal S$ is nonempty.
Every defining constraint is a nonstrict inequality or equality of continuous functions, so $\mathcal S$ is closed; the
velocity bounds $0\le b_i\le B_i$ (finite by Assumption~\ref{ass:path}) make $\mathcal S$ bounded.  Being closed and bounded in $\R^{N+1}$, $\mathcal S$ is
compact.

\emph{3) Greatest element:}  Because $\mathcal S$ is nonempty and compact, each coordinate maximum
$\bar b_j=\max_{\bm{b}\in\mathcal S} b_j$ for $j=0,\dots,N$ is attained by some $\bm{b}^{(j)}\in\mathcal S$.  Hence
$\bar{\bm{b}}=\bm{b}^{(0)}\vee\dots\vee \bm{b}^{(N)}\in\mathcal S$ by repeated closure under $\vee$.  By construction, $\bm{b}\le\bar{\bm{b}}$ for
every $\bm{b}\in\mathcal S$, so $\bar{\bm{b}}$ is the unique greatest element of $\mathcal S$.
\end{proof}

Thus Theorem~\ref{thm:lattice} extends the monotone-system results of \citet{consolini2019graph,consolini2019optimal,consolini2021sequential} to the exact nonlinear N-side jerk constraints via Lemma~\ref{lem:monotone}(3).

\begin{corollary}[Time lower bound and optimality test]\label{cor:cert}
For every feasible $\bm{b}\in\mathcal F$, $\bm{b}\le\bar{\bm{b}}$ and $T(\bar{\bm{b}})\le T(\bm{b})$.  In particular, $T(\bar{\bm{b}})$ is a lower
bound on the optimal time, and if $\bar{\bm{b}}$ satisfies the remaining constraints (the P-side and non-regular N-side jerk
constraints), then $\bar{\bm{b}}$ is a global minimizer of \eqref{eq:P}.
\end{corollary}
\begin{proof}
Since $\mathcal F\subseteq\mathcal S$, Theorem~\ref{thm:lattice} gives $\bm{b}\le\bar{\bm{b}}$ componentwise for every
$\bm{b}\in\mathcal F$, and $T(\bar{\bm{b}})\le T(\bm{b})$ follows because $T$ is decreasing in each $b_i$.  If $\bar{\bm{b}}\in\mathcal F$,
then $T(\bar{\bm{b}})\le T(\bm{b})$ for all $\bm{b}\in\mathcal F$, so $\bar{\bm{b}}$ is a global minimizer of \eqref{eq:P}.
\end{proof}
\begin{remark}[Why the P-side breaks the lattice]
Unlike the N-side, the P-side constraint $\sqrt{b_i}\,\ell_{i,p}(\bm{b})\le J_p$ does not yield a monotone upper bound on
$b_i$: raising a neighbor $b_{i-1}$ or $b_{i+1}$ can tighten the constraint rather than relax it.  Consequently,
closure under $\vee$ fails: for instance, with $c^-=c^+=1$, $c^0=-2$, and $J=1$, the three-sample profiles
$(b_{i-1},b_i,b_{i+1})=(2,1,0)$ and $(0,1,2)$ both give $\ell=0$ and satisfy the P-side, yet their componentwise
maximum $(2,1,2)$ yields $\sqrt{1}\cdot 2=2>1$.  Hence the feasible set $\mathcal F$ is not a lattice and the optimum
is not, in general, characterized by a greatest element: improving the time on an active P-side constraint requires
moving several samples together, some up and some down.  Proposition~S1 in the Supplementary Material makes this precise:
a natural monotone ascent scheme, which never decreases a sample, can stall at a non-KKT point, motivating the global
Newton steps of Section~\ref{sec:ipm}.
\end{remark}

\subsection{Computing \texorpdfstring{$\bar{\bm{b}}$}{b-bar} and a Strictly Feasible Start}\label{sec:oracle}
We now turn Theorem~\ref{thm:lattice} into a fast procedure to compute $\bar{\bm{b}}$ and warm-start the solver of
Section~\ref{sec:ipm}.

By Theorem~\ref{thm:lattice}, $\bar{\bm{b}}$ is the greatest fixed point of the monotone map
\begin{equation}
  \Phi(\bm{b})_i=\min\bigl\{B_i,\ U_1(\bm{b}_{-i}),\ U_2(\bm{b}_{-i}),\dots\bigr\},\qquad i\in\I,
\end{equation}
where $U_1,U_2,\dots$ are the monotone upper bounds on $b_i$ given by Lemma~\ref{lem:monotone} (with $b_0=b_N=0$
fixed).  The iteration $\bm{b}^{(0)}=\bm{B}$, $\bm{b}^{(k+1)}=\bm{\Phi}(\bm{b}^{(k)})$ decreases monotonically to $\bar{\bm{b}}$.  For velocity and
acceleration alone, this is the classical forward--backward pass of path parameterization \citep{consolini2019optimal}.
Because the N-side constraints couple three consecutive samples, plain fixed-point iteration propagates information
slowly.  We accelerate it using an exact $O(N)$ pass per axis for the N-side constraints (freezing $J_p/\sqrt{b_i}$ at
an estimate to obtain an outer bracketing of $\bar{\bm{b}}$) together with policy iteration across axes, at $O(Nm)$ cost per pass (Section~S1 of the Supplementary Material).

Once $\bar{\bm{b}}$ is computed, we obtain a strictly feasible starting point for the interior-point solver of
Section~\ref{sec:ipm} by scaling it down.

\begin{lemma}[Scaling]\label{lem:scaling}
Under Assumption~\ref{ass:path}, let $\bm{x}\in\R^{N+1}$ satisfy $0<x_i\le B_i$ for $i\in\I$ and $x_0=x_N=0$.  With
$L_{i,p}=e^+_{i,p}x_{i+1}+e^-_{i,p}x_i$, define the maximum constraint ratios
\begin{align*}
  r_a &= \max_{i,p}\frac{|a^+_{i,p}x_{i+1}+a^-_{i,p}x_i|}{A_p}, \\
  r_\tau &= \max_{i,p}\frac{|L_{i,p}|}{T_p-\operatorname{sgn}(L_{i,p})\gamma_{i,p}}, \\
  r_j &= \max_{i,p}\frac{|\sqrt{x_i}\,\ell_{i,p}(\bm{x})|}{J_p}.
\end{align*}
For any safety factor $\theta\in(0,1)$ and
$c=\theta\min\{1,\,1/r_a,\,1/r_\tau,\,r_j^{-2/3}\}$ (with $1/0=+\infty$), the point $c\bm{x}$ is strictly feasible for
\eqref{eq:P}.
\end{lemma}
\begin{proof}
By Assumption~\ref{ass:path}, $|\gamma_{i,p}|<T_p$ so $c>0$.  Velocity holds since $0<cx_i\le\theta B_i<B_i$; linear acceleration ratios scale by $c\le\theta/r_a$; torque satisfies $|cL_{i,p}+\gamma_{i,p}|<T_p$ via $c|L_{i,p}|\le\theta(T_p-\operatorname{sgn}(L_{i,p})\gamma_{i,p})$; and degree-$3/2$ homogeneous jerk ratios scale by $c^{3/2}\le\theta^{3/2}<1$.
\end{proof}

We apply Lemma~\ref{lem:scaling} to $\bar{\bm{b}}$ (or an approximation thereof; see Section~S1 of the Supplementary Material).  Because
$\bar{\bm{b}}$ already captures all constraints except the P-side, the scaled profile warm-starts the interior-point solver
close to the optimum.

\section{A Banded Primal--Dual Interior-Point Method}\label{sec:ipm}

We solve the nonconvex problem \eqref{eq:P} directly, without linearizing or convexifying the jerk constraints.  The
method is a feasible-path primal--dual barrier method; what makes it fast is that, by Remark~\ref{rem:locality},
every Newton system is pentadiagonal.

\subsection{Barrier Problem and Newton Step}
To compute each Newton step efficiently, we eliminate the dual variables and reduce the primal--dual system to a single
linear system in the interior speeds alone.

Write all $K=O(Nm)$ inequality constraints of \eqref{eq:P} in the form
$c_k(\bm{b})\le 0$, $k=1,\dots,K$; each constraint is normalized by its limit, e.g., the P-side jerk constraint is
$c_k(\bm{b})=\sqrt{b_i}\,\ell_{i,p}(\bm{b})/J_p-1$ and an acceleration constraint is
$c_k(\bm{b})=(a^+_{i,p}b_{i+1}+a^-_{i,p}b_i)/A_p-1$.  The boundary samples $b_0=b_N=0$ are fixed and the unknowns are
$\bm{x}=(b_1,\dots,b_{N-1})^\T\in\R^{N-1}$.  We keep $\bm{x}$ strictly feasible with positive slacks $s_k=-c_k(\bm{x})>0$
($k=1,\dots,K$).  For a barrier parameter $\mu>0$, the central path is defined by the perturbed KKT conditions
\citep{nocedal2006numerical}
\begin{align}
  \nabla T(\bm{x})+\sum_{k=1}^K z_k\nabla c_k(\bm{x})&=\bm{0}, \label{eq:kkt1}\\
  s_k z_k&=\mu,\qquad k=1,\dots,K, \label{eq:kkt2}
\end{align}
with multipliers $z_k>0$; as $\mu\to0$ they recover the KKT conditions of \eqref{eq:P}.  Applying Newton's method to
\eqref{eq:kkt1}--\eqref{eq:kkt2} with $\Delta s_k=-\nabla c_k^\T\Delta\bm{x}$ gives the multiplier step explicitly from the
second equation,
\begin{equation}\label{eq:dz}
  \Delta z_k=\frac{\mu-s_kz_k+z_k\nabla c_k^\T\Delta\bm{x}}{s_k},\qquad k=1,\dots,K.
\end{equation}
Substituting \eqref{eq:dz} into the linearization of \eqref{eq:kkt1} cancels $\sum_{k=1}^K z_k\nabla c_k$ and yields
the \emph{reduced Newton system}
\begin{equation}\label{eq:reduced}
  \bm{H}\,\Delta\bm{x}=-\bm{g},
\end{equation}
where
\begin{align}
  \bm{H} &= \nabla^2T+\sum_{k=1}^K z_k\nabla^2c_k+\sum_{k=1}^K\frac{z_k}{s_k}\nabla c_k\nabla c_k^\T, \label{eq:H}\\
  \bm{g} &= \nabla T+\sum_{k=1}^K\frac{\mu}{s_k}\nabla c_k. \label{eq:g}
\end{align}
Here $\bm{g}$ is the gradient of the logarithmic barrier function
\begin{equation}\label{eq:barrier}
  f_\mu(\bm{x})=T(\bm{x})-\mu\sum_{k=1}^K\log s_k(\bm{x}).
\end{equation}

\subsection{Pentadiagonal Structure and Linear-Time Solve}
By the locality of the constraints (Remark~\ref{rem:locality}), the reduced matrix $\bm{H}$ in \eqref{eq:H} is
pentadiagonal, allowing each Newton step to be assembled and solved in linear time.

\begin{lemma}\label{lem:band}
The reduced matrix $\bm{H}$ satisfies $H_{jl}=0$ whenever $|j-l|>2$.  Forming $\bm{H}$ and $\bm{g}$ costs $O(Nm)$ operations, and
when $\bm{H}\succ 0$, solving \eqref{eq:reduced} by a banded Cholesky factorization costs $O(N)$ operations.
\end{lemma}
\begin{proof}
The objective $T(\bm{x})=\sum_{i\in\I} h\,x_i^{-1/2}$ is separable, so $\nabla^2T$ is diagonal.  Every constraint $c_k$
depends on at most the three samples $b_{i-1},b_i,b_{i+1}$ (Remark~\ref{rem:locality}); hence $\nabla c_k$ and
$\nabla^2c_k$ are supported on a set of indices of diameter at most $2$, and each term $z_k\nabla^2c_k$ and
$(z_k/s_k)\nabla c_k\nabla c_k^\T$ adds entries only at positions with $|j-l|\le2$.  There are $K=O(Nm)$ constraints,
each contributing a constant number of entries.  The Cholesky factor of a symmetric positive definite matrix of
bandwidth $2$ has the same bandwidth, and the factorization and the two triangular solves cost $O(N\cdot 2^2)=O(N)$.
\end{proof}

The derivatives needed to assemble $\bm{H}$ and $\bm{g}$ are explicit.  Writing $F_{i,p}(\bm{b})=\sqrt{b_i}\,\ell_{i,p}(\bm{b})$ for the
jerk term in \eqref{eq:djerk} (so $c_k(\bm{b})=\pm F_{i,p}(\bm{b})/J_p-1$) and dropping $(i,p)$ for brevity, its nonzero partial
derivatives are
\begin{align*}
  \frac{\partial F}{\partial b_i} &= \frac{\ell}{2\sqrt{b_i}}+\sqrt{b_i}\,c^0, \\
  \frac{\partial F}{\partial b_{i\pm1}} &= \sqrt{b_i}\,c^\pm, \\
  \frac{\partial^2F}{\partial b_i^2} &= \frac{c^0}{\sqrt{b_i}}-\frac{\ell}{4\,b_i^{3/2}}, \\
  \frac{\partial^2F}{\partial b_i\partial b_{i\pm1}} &= \frac{c^\pm}{2\sqrt{b_i}}.
\end{align*}
All other second partial derivatives of $F$ vanish.  The objective gives
$\partial T/\partial b_i=-\tfrac12 h\,b_i^{-3/2}$ and $\partial^2T/\partial b_i^2=\tfrac34 h\,b_i^{-5/2}$.  All other
constraints are affine and thus have zero Hessian.

Because of the nonconvex jerk constraints, $\bm{H}$ may be indefinite away from the solution.  We then factor $\bm{H}+\delta\bm{I}$
(with $\bm{I}$ the identity matrix) with the smallest $\delta\in\{0,\allowbreak 10^{-8}\|\bm{H}\|_\infty,\allowbreak 10^{-7}\|\bm{H}\|_\infty,\dots\}$ for
which the banded Cholesky succeeds.  Since $\bm{H}+\delta\bm{I}\succ 0$, the resulting step satisfies
$\bm{g}^\T\Delta\bm{x}=-\bm{g}^\T(\bm{H}+\delta\bm{I})^{-1}\bm{g}<0$ (a descent direction for $f_\mu$) while preserving the pentadiagonal
bandwidth.

\subsection{Algorithm}
Algorithm~\ref{alg:ipm} summarizes the method.  Three details matter in practice.

\emph{1) Line search on the true constraints:}  The fraction-to-the-boundary rule computes the largest $a_{\max}\le1$
with $\bm{s}+a_{\max}\Delta\bm{s}\ge(1-\xi)\bm{s}$ (for a parameter $\xi\in(0,1)$) for the \emph{linearized} slacks.  Because the
jerk constraints are nonlinear, the full step $a_{\max}$ is almost always rejected by the true constraints; we
therefore start the backtracking at $0.97\,a_{\max}$ and accept the first $a$ for which all true slacks
$s_k(\bm{x}+a\Delta\bm{x})$ are positive and the Armijo condition
$f_\mu(\bm{x}+a\Delta\bm{x})\le f_\mu(\bm{x})+10^{-4}a\,\bm{g}^\T\Delta\bm{x}$ holds.  The iterate therefore stays strictly
feasible for the nonlinear problem at all times.  The dual step size $a_z\le1$ is chosen similarly by
$\bm{z}+a_z\Delta\bm{z}\ge(1-\xi)\bm{z}$.

\emph{2) Barrier parameter:}  We set the initial value $\mu=\max(\gamma_0 T(\bm{x})/K,10^{-12})$, with $\gamma_0=1$ when torque constraints are present to better center tighter starts, and $\gamma_0=10^{-2}$ otherwise.  When $-\bm{g}^\T\Delta\bm{x}\le 10^{-2}K\mu$ and $K\mu>\varepsilon T(\bm{x})$, the iterate is close to
the central path and we decrease $\mu\leftarrow\max(\mu_{\min},\min(0.2\mu,\mu^{3/2}))$, where $0<\mu_{\min}<\varepsilon T(\bm{x})/K$ is a
small floor.

\emph{3) Stopping criterion:}  We stop when $K\mu\le\varepsilon\,T(\bm{x})$ and $-\bm{g}^\T\Delta\bm{x}\le\varepsilon\,T(\bm{x})$ ($\varepsilon=10^{-9}$ by default), requiring both the target barrier complementarity $K\mu$ and the barrier Newton decrement to be small relative to $T(\bm{x})$.  Because \eqref{eq:P} is nonconvex and primal and dual steps differ, this serves as a barrier stopping test rather than a KKT or global optimality guarantee, which is certified independently in Section~\ref{sec:cert}.

In implementation, each $O(Nm)$ iteration operates on contiguous compiled arrays with no symbolic analysis, fill-in, or modeling-layer overhead, and interior-point iteration counts grow only slowly with $N$ (Section~\ref{sec:exp-scale}).

\begin{algorithm}[t]
\caption{Banded interior-point solver for \eqref{eq:P}}\label{alg:ipm}
\begin{algorithmic}[1]
\Require strictly feasible $\bm{x}$ (Lemma~\ref{lem:scaling}), tolerance $\varepsilon$
\State $\bm{s}\gets -\bm{c}(\bm{x})$, $\mu\gets\max(\gamma_0 T(\bm{x})/K,10^{-12})$, $z_k\gets\mu/s_k$
\Loop
  \State assemble $\bm{H}$ and $\bm{g}$ from \eqref{eq:H}--\eqref{eq:g} \Comment{$O(Nm)$}
  \State solve $(\bm{H}+\delta\bm{I})\Delta\bm{x}=-\bm{g}$ (Cholesky) \Comment{$O(N)$}
  \If{$K\mu\le\varepsilon T(\bm{x})$ \textbf{and} $-\bm{g}^\T\Delta\bm{x}\le\varepsilon T(\bm{x})$}
    \State \Return $\bm{x}$, $\bm{z}$
  \EndIf
  \If{$-\bm{g}^\T\Delta\bm{x}\le10^{-2}K\mu$ \textbf{and} $K\mu>\varepsilon T(\bm{x})$}
    \State $\mu\gets\max(\mu_{\min},\min(0.2\mu,\mu^{3/2}))$; \textbf{continue}
  \EndIf
  \State compute $\Delta\bm{z}$ from \eqref{eq:dz}
  \State find $a_{\max}, a_z\le1$ by fraction-to-the-boundary
  \State backtrack $a$ from $0.97\,a_{\max}$ until $\bm{s}(\bm{x}+a\Delta\bm{x})>\bm{0}$ and Armijo holds
  \State $\bm{x}\gets \bm{x}+a\Delta\bm{x}$, $\bm{s}\gets -\bm{c}(\bm{x})$, $\bm{z}\gets \bm{z}+a_z\Delta\bm{z}$
\EndLoop
\end{algorithmic}
\end{algorithm}

\subsection{Extensions}\label{sec:ext}
Nothing in Algorithm~\ref{alg:ipm} depends on the discretization of Section~\ref{sec:disc} beyond locality
(Remark~\ref{rem:locality}).  It extends directly to both a neighbor-mean discretization with a trapezoidal objective
(still pentadiagonal) and the state--control discretization of reachability methods \citep{dio2025topp3,wang2026rddp}
(bandwidth~$4$ via banded $\bm{L}\bm{D}\bm{L}^\T$).  In both cases, the per-iteration cost remains $O(Nm)$.  Likewise, zero endpoint
acceleration is achieved by tightening $B_1$ and $B_{N-1}$ and bridging the first and last intervals with a closed-form
zero-acceleration segment, leaving the solver and discrete-problem certificate unchanged.  Full details are given in
Section~S2 of the Supplementary Material, with experiments in Section~\ref{sec:exp}.

\section{Linear-Time Global Optimality Certificate}\label{sec:cert}

Because \eqref{eq:P} is nonconvex, Algorithm~\ref{alg:ipm} returns only an approximate KKT point and does not by itself
guarantee global optimality.  This section certifies the solution \emph{a posteriori}: we formulate a convex relaxation
of \eqref{eq:P}, derive its Lagrangian dual in closed form, and evaluate that dual directly at the rescaled multipliers
from Algorithm~\ref{alg:ipm}, without solving the relaxation itself.  In $O(Nm)$ operations, this yields a rigorous
lower bound on the optimal time and a pointwise sign condition that guarantees global optimality of the discretized problem \eqref{eq:P}.

\subsection{Convex Relaxation}
Because the nonconvex problem \eqref{eq:P} does not directly yield a global lower bound, we first construct a
convex relaxation \eqref{eq:R} whose optimal objective value bounds that of \eqref{eq:P} from below.

Let $\bm{U}\le \bm{B}$ be any componentwise upper bound on the feasible set of \eqref{eq:P}, for example $\bm{U}=\bm{B}$ or the greatest element $\bar{\bm{b}}$ of
Theorem~\ref{thm:lattice}.  Introduce one auxiliary variable $t_i$ per interior sample to relax $t_i=h/\sqrt{b_i}$ to $t_i\ge h/\sqrt{b_i}$, turning each jerk constraint $\pm\ell_{i,p}(\bm{b})\le J_p/\sqrt{b_i}$ into a linear inequality, and consider
\begin{problem}[Convex relaxation \textup{(R)}]\label{prob:relax}
\begin{equation}\label{eq:R}\tag{R}
\begin{alignedat}{2}
&\min_{\bm{b},\,\bm{t}}\quad && \sum_{i\in\I} t_i\\
&\ \text{s.t.} && 0<b_i\le U_i,\qquad t_i\ge h/\sqrt{b_i},\\
&              && \pm\,\ell_{i,p}(\bm{b})\le J_p\,t_i/h,\\
&              && \bigl|a^+_{i,p}\, b_{i+1}+a^-_{i,p}\, b_i\bigr|\le A_p,\\
&              && \bigl|e^+_{i,p}\, b_{i+1}+e^-_{i,p}\, b_i+\gamma_{i,p}\bigr|\le T_p,
\end{alignedat}
\end{equation}
with the same index ranges as in \eqref{eq:P}.
\end{problem}
We write $D_i=\{(b_i,t_i):0<b_i\le U_i,\ t_i\ge h/\sqrt{b_i}\}$ for the set defined by the first line.
This is the relaxation of \citet{consolini2024convex}, written per axis and with the bound $0<b_i\le U_i$ kept as part of the domain
$D_i$.  The set $D_i$ is convex because $h/\sqrt{b_i}$ is convex for $b_i>0$, and all other constraints are linear.  Let $\mathrm{val}(\cdot)$ denote the optimal objective value of a problem.

\begin{lemma}\label{lem:relax}
The relaxation obeys $\mathrm{val}\eqref{eq:R}\le\mathrm{val}\eqref{eq:P}$.
\end{lemma}
\begin{proof}
Let $\bm{b}$ be feasible for \eqref{eq:P} and set $t_i=h/\sqrt{b_i}$.  Then $(b_i,t_i)\in D_i$ because $\bm{b}\le \bm{U}$.  Moreover, the
acceleration and torque constraints are unchanged, and the jerk constraints of \eqref{eq:P} imply
$\pm\ell_{i,p}(\bm{b})\le J_p/\sqrt{b_i}=J_pt_i/h$.  The objective values coincide: $\sum_it_i=T(\bm{b})$.  Minimizing over all feasible $\bm{b}$ yields the claim.
\end{proof}

The relaxation is exact whenever an optimal solution $(\bm{b},\bm{t})$ of \eqref{eq:R} satisfies $t_i=h/\sqrt{b_i}$ for all $i\in\I$; the key observation
of \citet{consolini2024convex} is that the nonconvex factor $\sqrt{b_i}$ in the jerk constraints is inversely proportional to the objective term $h/\sqrt{b_i}$ at the same sample, so a single auxiliary variable $t_i$ couples them.

\subsection{Closed-Form Lagrangian Dual}
Solving the convex relaxation \eqref{eq:R} directly requires a slow conic
solver.  To obtain a rigorous lower bound on \eqref{eq:R}, and hence on \eqref{eq:P}, in $O(Nm)$ operations instead,
we form its Lagrangian dual by moving all coupling linear constraints into the objective with nonnegative multipliers
while keeping $(b_i,t_i)\in D_i$ in the domain.  By weak duality, minimizing this Lagrangian over $(\bm{b},\bm{t})$ gives a valid
lower bound for any nonnegative multipliers, and removing the coupling allows the minimization to decouple across grid
samples into closed-form one-dimensional problems.

Assign multipliers $y^\pm_{i,p}\ge0$ to the jerk constraints
$\pm\ell_{i,p}(\bm{b})-J_pt_i/h\le0$ and $\lambda^\pm_{i,p}\ge0$ to the acceleration and torque constraints written uniformly as
$\pm(r_{i,p}(\bm{b})+\gamma_{i,p})-L_p\le0$, where $(r_{i,p}(\bm{b}),\gamma_{i,p},L_p)$ equals
$(a^+_{i,p}b_{i+1}+a^-_{i,p}b_i,0,A_p)$ for acceleration and $(e^+_{i,p}b_{i+1}+e^-_{i,p}b_i,\gamma_{i,p},T_p)$ for
torque.  The Lagrangian is
\begin{multline*}
\mathcal L=\sum_{i\in\I}\bigl(\nu_i t_i+\eta_i b_i\bigr)
  -\sum_{i,p}L_p\bigl(\lambda^+_{i,p}+\lambda^-_{i,p}\bigr)\\
  +\sum_{i,p}\gamma_{i,p}\bigl(\lambda^+_{i,p}-\lambda^-_{i,p}\bigr),
\end{multline*}
where the coefficients of $t_i$ and $b_i$ are
\begin{align}
  \nu_i &= 1-\frac1h\sum_p J_p\bigl(y^+_{i,p}+y^-_{i,p}\bigr), \label{eq:nu}\\
  \eta_j &= \frac{\partial}{\partial b_j}\Bigl[\sum_{i,p}(y^+_{i,p}-y^-_{i,p})\,\ell_{i,p}(\bm{b})\Bigr.\notag\\
          &\qquad\quad\Bigl.+\sum_{i,p}(\lambda^+_{i,p}-\lambda^-_{i,p})\,r_{i,p}(\bm{b})\Bigr]. \label{eq:eta}
\end{align}
Because
the bracketed expression in \eqref{eq:eta} is linear in $\bm{b}$, both $\bm{\nu}$ and $\bm{\eta}$ are independent of $(\bm{b},\bm{t})$, and
each $\eta_j$ depends on at
most three jerk constraints, two acceleration constraints, and two torque constraints per axis.  The dual function
$q(\bm{y},\bm{\lambda})=\inf_{(b_i,t_i)\in D_i}\mathcal L$ therefore separates across
samples as
\begin{multline}\label{eq:q}
  q(\bm{y},\bm{\lambda})=\sum_{i\in\I}\varphi_i(\nu_i,\eta_i)-\sum_{i,p}L_p(\lambda^+_{i,p}+\lambda^-_{i,p})\\
  +\sum_{i,p}\gamma_{i,p}(\lambda^+_{i,p}-\lambda^-_{i,p}),
\end{multline}
where each sample $i\in\I$ contributes an independent subproblem
\begin{equation}
  \varphi_i(\nu_i,\eta_i)=\inf_{(b_i,t_i)\in D_i}\bigl(\nu_i t_i+\eta_i b_i\bigr),
\end{equation}
which admits a closed form.  If $\nu_i<0$, then $t_i\to\infty$ gives $-\infty$.  If $\nu_i\ge0$, the minimum over $t_i$ is
attained at $t_i=h/\sqrt{b_i}$, and it remains to minimize $\psi_i(b_i)=\nu_i h\,b_i^{-1/2}+\eta_i b_i$ over $0<b_i\le U_i$.
When $\nu_i=0$, $\psi_i(b_i)=\eta_i b_i$ is linear on $(0,U_i]$ with infimum $\min(0,\eta_i U_i)$.  When $\nu_i>0$ and
$\eta_i>0$, $\psi_i$ is strictly convex and $\psi_i'(b_i)=-\tfrac12\nu_ih\,b_i^{-3/2}+\eta_i=0$ yields the unique
stationary point
\begin{equation}
  b_i^\ast=\Bigl(\frac{\nu_ih}{2\eta_i}\Bigr)^{2/3},
\end{equation}
at which $\nu_ih\,(b_i^\ast)^{-1/2}=2\eta_ib_i^\ast$ and hence $\psi_i(b_i^\ast)=3\eta_ib_i^\ast$.  Otherwise (when
$\nu_i>0$ and either $\eta_i\le0$ or $b_i^\ast\ge U_i$), $\psi_i$ is decreasing on $(0,U_i]$ and attains its minimum at
the right endpoint $b_i=U_i$.  Altogether, for $\nu_i\ge0$,
\begin{equation}\label{eq:phi}
\varphi_i=
\begin{cases}
 \min(0,\,\eta_iU_i), & \text{if } \nu_i=0,\\
 3\,\eta_i\,b_i^\ast, & \text{if } \nu_i>0,\ \eta_i>0,\ b_i^\ast<U_i,\\
 \nu_i h\,U_i^{-1/2}+\eta_iU_i, & \text{otherwise},
\end{cases}
\end{equation}
so evaluating $q(\bm{y},\bm{\lambda})$ in \eqref{eq:q}
costs $O(Nm)$ operations.

\begin{theorem}[Certified lower bound]\label{thm:weak}
For all $\bm{y},\bm{\lambda}\ge\bm{0}$ such that $\nu_i\ge0$ for every $i$,
\[ q(\bm{y},\bm{\lambda})\ \le\ \mathrm{val}\eqref{eq:R}\ \le\ \mathrm{val}\eqref{eq:P}. \]
\end{theorem}
\begin{proof}
For any $(\bm{b},\bm{t})$ feasible for \eqref{eq:R}, every constraint is $\le0$ and every multiplier is $\ge0$, so
$\sum_it_i\ge\mathcal L(\bm{b},\bm{t})\ge q(\bm{y},\bm{\lambda})$.  Minimizing over $(\bm{b},\bm{t})$ gives the first inequality; the second is
Lemma~\ref{lem:relax}.
\end{proof}

The bound holds for \emph{any} admissible multipliers; how they were obtained, and how accurately, affects only the
tightness of the bound, never its validity.

\subsection{Certification from Interior-Point Multipliers}
Although Algorithm~\ref{alg:ipm} solves the nonconvex problem \eqref{eq:P} only to a local KKT point, we do not optimize the dual function \eqref{eq:q} to certify it; instead, we map the multipliers already returned by Algorithm~\ref{alg:ipm} directly into dual variables for \eqref{eq:R}.  A single pointwise sign test on these mapped multipliers then certifies global optimality in $O(Nm)$ operations, matching the tightness of \eqref{eq:R} at nondegenerate KKT points, and further localizes every global optimum.

The jerk constraint of Algorithm~\ref{alg:ipm} is $c_k=\sqrt{b_i}\,\ell_{i,p}/J_p-1$ (P-side; the N-side has the opposite
sign) with multiplier $z_k$.  At $t_i=h/\sqrt{b_i}$ the corresponding constraint of \eqref{eq:R} is
\[\ell_{i,p}-\frac{J_p}{h}t_i=\frac{J_p}{\sqrt{b_i}}\Bigl(\frac{\sqrt{b_i}\,\ell_{i,p}}{J_p}-1\Bigr)=\frac{J_p}{\sqrt{b_i}}\,c_k,\]
the same constraint multiplied by the positive factor $J_p/\sqrt{b_i}$.  To keep each multiplier--constraint product unchanged in the Lagrangian, we set
\begin{equation}\label{eq:map}
  y^\pm_{i,p}=z_k\,\frac{\sqrt{b_i}}{J_p},\qquad \lambda^\pm_{i,p}=\frac{z_k}{L_p}
\end{equation}
for the jerk and acceleration/torque constraints, respectively (with $z_k$ the corresponding interior-point multiplier), and evaluate \eqref{eq:q}.  The certified relative gap is
$(T(\bm{b})-q(\bm{y},\bm{\lambda}))/T(\bm{b})$.

The next theorem gives the pointwise sign test that certifies global optimality.
\begin{theorem}[Exactness test]\label{thm:exact}
Let $\bm{b}$ be a KKT point of \eqref{eq:P} with $b_i>0$ for $i\in\I$, with multipliers $\bm{z}\ge\bm{0}$ for the inequality constraints and $\bm{\zeta}\ge\bm{0}$ for
the velocity bounds, and let $(\bm{y},\bm{\lambda})$ be given by \eqref{eq:map}.  If
\begin{equation}\label{eq:nutest}
  \nu_i=1-\frac1h\sum_pJ_p\bigl(y^+_{i,p}+y^-_{i,p}\bigr)\ \ge\ 0\qquad\text{for all } i\in\I,
\end{equation}
then $q(\bm{y},\bm{\lambda})=T(\bm{b})$.  Consequently $\bm{b}$ is a global minimizer of \eqref{eq:P} and the relaxation \eqref{eq:R}
is exact.
\end{theorem}
\begin{proof}
We show that $(b_i,h/\sqrt{b_i})$ attains the minimum in $\varphi_i(\nu_i,\eta_i)$ for every $i$.  Then
$q(\bm{y},\bm{\lambda})=\mathcal L(\bm{b},h/\sqrt{\bm{b}})$, and since every positive multiplier sits on a constraint active in both \eqref{eq:P} and \eqref{eq:R} at $t_i=h/\sqrt{b_i}$, complementary slackness gives $q(\bm{y},\bm{\lambda})=T(\bm{b})$.

Because $\nu_i\ge0$, the minimum in $\varphi_i$ over $t_i\ge h/\sqrt{b_i}$ is attained at $t_i=h/\sqrt{b_i}$, leaving the convex problem $\min_{x\in(0,U_i]}\psi_i(x)$ with $\psi_i(x)=\nu_ih\,x^{-1/2}+\eta_ix$.  In the stationarity condition of \eqref{eq:P} with respect to $b_i$, the objective contributes $-\tfrac12 h\,b_i^{-3/2}$ and the velocity bound $b_i/B_i\le 1$ contributes $\zeta_i/B_i$.  Each active jerk constraint $\sigma\sqrt{b_i}\,\ell_{i,p}/J_p=1$ with $\sigma=\pm1$ centered at $i$ contributes
\[
 z_k\frac{\sigma}{J_p}\Bigl(\sqrt{b_i}\frac{\partial\ell_{i,p}}{\partial b_i}+\frac{\ell_{i,p}}{2\sqrt{b_i}}\Bigr)
 =\sigma y^\pm_{i,p}\frac{\partial\ell_{i,p}}{\partial b_i}+\frac{J_p y^\pm_{i,p}}{2b_i^{3/2}} ,
\]
by \eqref{eq:map} and $\sigma\ell_{i,p}=J_p/\sqrt{b_i}$.  All remaining constraints depend linearly on $b_i$ and combine with the first term above to form $\eta_i$, so stationarity simplifies to
\[
 -\frac{h}{2b_i^{3/2}}+\frac{1}{2b_i^{3/2}}\sum_pJ_p\bigl(y^+_{i,p}+y^-_{i,p}\bigr)+\eta_i+\frac{\zeta_i}{B_i}=0,
\]
which by \eqref{eq:nutest} reads $\psi_i'(b_i)=-\zeta_i/B_i\le0$.  If $\zeta_i=0$, then
$\psi_i'(b_i)=0$ so $b_i$ minimizes the convex function $\psi_i$; if $\zeta_i>0$, the velocity bound is active,
so $b_i\le U_i\le B_i=b_i$ forces $b_i=U_i$, and $\psi_i'(U_i)\le0$ ensures $b_i$ minimizes $\psi_i$ on $(0,U_i]$.
\end{proof}

The certificate satisfies two further properties.  First, the test \eqref{eq:nutest} is sharp: for $\bm{U}=\bm{B}$ at any nondegenerate KKT point of \eqref{eq:P}, Theorem~\ref{thm:char} in Appendix~\ref{app:cert} shows that \eqref{eq:nutest} holds if and only if $\mathrm{val}\eqref{eq:R}=T(\bm{b})$, because $\nu_i$ is precisely the KKT multiplier of $t_i\ge h/\sqrt{b_i}$ in \eqref{eq:R}.  Thus the $O(Nm)$ test loses nothing relative to solving \eqref{eq:R} to optimality (when it fails, $\mathrm{val}\eqref{eq:R}<T(\bm{b})$, so either $\bm{b}$ is suboptimal or the relaxation has a nonzero gap) and unlike \citet{consolini2024convex}, it requires no optimal dual solution.  Second, beyond bounding the optimal travel time, a small gap $\Delta=T(\bm{b})-q(\bm{y},\bm{\lambda})$ also rules out substantially different faster speed profiles: Corollary~\ref{cor:local} in Appendix~\ref{app:cert} shows that every global minimizer, and indeed every feasible profile at least as fast as $\bm{b}$, must stay inside a pointwise interval around each $b_i$ whose relative half-width shrinks as $\sqrt{\Delta}$, and guarantees a unique global minimizer when $\Delta=0$ and $(\nu_i,\eta_i)\neq(0,0)$ everywhere.

Checking \eqref{eq:nutest} and evaluating \eqref{eq:q} cost $O(Nm)$ operations (Section~\ref{sec:exp}).  In practice, Algorithm~\ref{alg:ipm} stops at a finite tolerance $\varepsilon$ rather than an exact KKT point, so the certified relative gap $(T(\bm{b})-q(\bm{y},\bm{\lambda}))/T(\bm{b})$ is not strictly zero but is typically of the order of $\varepsilon$ (Section~\ref{sec:exp}).

When \eqref{eq:nutest} fails at a few samples, the mapped multipliers must be repaired to satisfy $\nu_i\ge0$ before Theorem~\ref{thm:weak} applies.  Simply scaling down the jerk multipliers at the offending samples until $\nu_i=0$ preserves validity, but often yields a loose bound.  Instead, we open a small local window around the offending samples, freeze all multipliers outside the window, and adjust only the few multipliers inside the window to maximize the dual function \eqref{eq:q}.  This reduces to the dual of a tiny convex subproblem with $O(m)$ constraints per window sample, making the repair very fast.  By Theorem~\ref{thm:weak}, once the repaired multipliers satisfy $\nu_i\ge0$ everywhere, \eqref{eq:q} yields a rigorous global lower bound even if the window subproblem is not solved to optimality (Section~\ref{sec:exp}).

\section{Experiments and Discussion}\label{sec:exp}
We evaluate the proposed solver and optimality certificate across diverse benchmarks spanning 6-DOF and 7-DOF manipulators, joint-space and Cartesian paths, kinematic and multi-payload torque-limited dynamics, free and zero endpoint accelerations, and grid sizes up to $N=16000$.

\subsection{Setup}
\paragraph{Methods.}
We compare against the baselines in Table~\ref{tab:methods}, each re-implemented in a unified Python/Numba \citep{lam2015numba} framework.  All custom inner loops, including TOPP3-RA-IRC's stage projections and 2D/3D Seidel LPs, are Numba-compiled to native code, while LP/SOCP/NLP subproblems call compiled C++/Rust solvers HiGHS \citep{huangfu2018highs}, Clarabel \citep{goulart2024clarabel}, IPOPT \citep{wachter2006ipopt}, or FATROP \citep{vanroye2023fatrop}.  Each baseline preserves its original algorithm and constraint set (extending scalar-path baselines \citep{chen2021scts,fan2013lp,dong2017lp,consolini2024convex,consolini2021sequential} to per-joint limits and adding trust-region/backtracking safeguards to SLP \citep{lee2024slp}).  Kinematic-only baselines are tested without torque constraints, and torque-capable baselines on the full problem.  All methods run in the same process pinned to a single core (Intel Core i7-12700H, Windows~11, high-performance mode), timed alternately in rotated order; we report the minimum over up to five repetitions.  Because all baselines share one Python/Numba framework, absolute solve times differ from native compiled implementations (e.g., the Rust implementation of TOPP3-RA-IRC in \citet{wang2026rddp}); Section~\ref{sec:exp-orig} therefore also compares directly on the public benchmark of \citet{wang2026rddp}.  IPOPT \citep{wachter2006ipopt} serves as a high-accuracy reference solver (two starting points, tolerance $10^{-11}$; reported solve time sums both runs).  The source code is publicly available at \codeurl.

\begin{table*}[t]
\centering
\caption{Compared methods.  ``Torque'': whether the original formulation includes torque limits.  ``Ours (neighbor mean)'' applies Algorithm~\ref{alg:ipm} to the neighbor-mean discretization of Section~\ref{sec:ext}; FATROP is evaluated separately in Section~\ref{sec:exp-fatrop}.}\label{tab:methods}
\footnotesize
\begin{tabular}{@{}lllc@{}}
\toprule
Method & Reference & Discretization & Torque\\
\midrule
Ours & -- & central factor & yes\\
Ours (neighbor mean) & -- & neighbor mean & yes\\
TOPP3-RA-IRC (IRC) & \citealp{wang2026rddp} & state--control & yes\\
TOTP-SPLP (SPLP) & \citealp{wang2026ijmtm} & state--control & yes\\
SLP & \citealp{lee2024slp} & $b$ grid & yes\\
Two-step LP & \citealp{chen2021scts,fan2013lp,dong2017lp} & $b$ grid & no\\
Convex relaxation (Convex) & \citealp{consolini2024convex} & central factor & no\\
Sequential & \citealp{consolini2021sequential} & neighbor mean & no\\
IPOPT & \citealp{wachter2006ipopt} & both & yes\\
FATROP & \citealp{vanroye2023fatrop} & central factor & yes\\
\bottomrule
\end{tabular}
\end{table*}

\paragraph{Metrics.}
\emph{Solve time} measures wall-clock computation time from problem data to velocity profile, including each method's model setup and initialization.  \emph{Optimality} compares travel times on a common measure, the piecewise-linear interpolant of $\bm{b}$ (Section~\ref{sec:disc}), after scaling any constraint-violating profile down to strict feasibility via Lemma~\ref{lem:scaling}.  Each $b$-grid method is checked under its own discretization, while state--control baselines are checked on the central-factor grid here and under their native discretization in Section~\ref{sec:exp-native}.  We report the relative excess $\Delta T$ over the best high-accuracy solution of each instance (ours or IPOPT).  \emph{Feasibility} reports the worst-case constraint ratio relative to the limits.

\subsection{Speed and Optimality}
We first compare solve time, travel-time optimality, and feasibility against all baselines in Table~\ref{tab:methods} on a 6-DOF joint-space benchmark.  We generate 20 random quintic paths using the velocity limits, torque limits, and rigid-body dynamics of a UR10e arm ($m=6$) carrying a $10$\,kg payload, with acceleration limits $\bm{A}=(8,8,8,10,10,10)$\,rad/s$^2$ and jerk limits $J\in\{50,20,10\}$\,rad/s$^3$ across all joints.  Each path interpolates six waypoints with uniform steps in $[-1.2,1.2]$\,rad within the $\pm 360^\circ$ joint range, yielding $11$--$23$ joint reversals per path.  Evaluating on $N\in\{1000,4000\}$ yields 60 instances per grid (rest-to-rest with free endpoint acceleration), spanning regimes from torque-limited at large $J$ to jerk-dominated at small $J$.

\begin{table*}[t]
\centering
\caption{Median solve time and travel-time excess over $60$ instances per setting.  $t$: solve time (ms, or s where marked); $\times$: per-instance solve-time ratio relative to Ours ($\varepsilon=10^{-9}$, $>1$ is slower); $\Delta T$: relative travel-time excess (\%) over the best feasible solution; ``--'': not applicable (Table~\ref{tab:methods}).  Two-step LP shows the range over \citet{chen2021scts,fan2013lp,dong2017lp}; Sequential is run at $N=1000$ only; TOTP-SPLP enforces zero endpoint acceleration; SLP reaches its iteration limit on one torque instance per grid.}\label{tab:main}
\setlength{\tabcolsep}{3.2pt}
\footnotesize
\begin{tabular}{@{}l rrr rrr rrr rrr@{}}
\toprule
& \multicolumn{6}{c}{Kinematic problem} & \multicolumn{6}{c}{With torque limits (10\,kg payload)}\\
\cmidrule(lr){2-7}\cmidrule(l){8-13}
& \multicolumn{3}{c}{$N=1000$} & \multicolumn{3}{c}{$N=4000$} & \multicolumn{3}{c}{$N=1000$} & \multicolumn{3}{c}{$N=4000$}\\
\cmidrule(lr){2-4}\cmidrule(lr){5-7}\cmidrule(lr){8-10}\cmidrule(l){11-13}
Method & $t$ & $\times$ & $\Delta T$ & $t$ & $\times$ & $\Delta T$ & $t$ & $\times$ & $\Delta T$ & $t$ & $\times$ & $\Delta T$\\
\midrule
Ours ($\varepsilon=10^{-9}$) & 6.07 & 1 & 0.008 & 28.2 & 1 & 0.001 & 8.27 & 1 & 0.007 & 38.5 & 1 & 0.001 \\
Ours ($\varepsilon=10^{-5}$) & 5.15 & 0.85 & 0.008 & 23.8 & 0.88 & 0.001 & 7.07 & 0.86 & 0.007 & 32.4 & 0.90 & 0.001 \\
Ours, neighbor mean & 6.89 & 1.13 & 0.000 & 31.2 & 1.16 & 0.000 & 8.98 & 1.07 & 0.000 & 41.6 & 1.12 & 0.000 \\
TOPP3-RA-IRC, 1 round & 17.2 & 2.87 & 2.574 & 63.9 & 2.22 & 2.457 & 19.9 & 2.39 & 3.010 & 74.2 & 1.88 & 2.320 \\
TOPP3-RA-IRC, 3 rounds & 51.5 & 8.52 & 0.741 & 192 & 6.57 & 0.574 & 59.3 & 7.09 & 0.872 & 221 & 5.57 & 0.572 \\
Two-step LP & 213--256 & 34--41 & 1.773 & 2.5--3.3\,s & 86--120 & 1.772 & \multicolumn{3}{c}{--} & \multicolumn{3}{c}{--} \\
Convex relaxation & 152 & 26 & 0.008 & 0.859\,s & 33 & 0.001 & \multicolumn{3}{c}{--} & \multicolumn{3}{c}{--} \\
SLP & 306 & 50 & 0.000 & 4.05\,s & 142 & 0.000 & 0.424\,s & 54 & 0.000 & 5.75\,s & 162 & 0.000 \\
TOTP-SPLP & \multicolumn{3}{c}{--} & \multicolumn{3}{c}{--} & 3.62\,s & 457 & 4.854 & 53.1\,s & 1416 & 7.104 \\
Sequential & 9.74\,s & 1583 & 0.000 & \multicolumn{3}{c}{--} & \multicolumn{3}{c}{--} & \multicolumn{3}{c}{--} \\
IPOPT & 0.900\,s & 152 & 0.008 & 5.41\,s & 202 & 0.001 & 1.72\,s & 210 & 0.007 & 10.1\,s & 280 & 0.001 \\
\bottomrule
\end{tabular}
\end{table*}

\begin{figure}[t]
\centering
\includegraphics[width=\columnwidth]{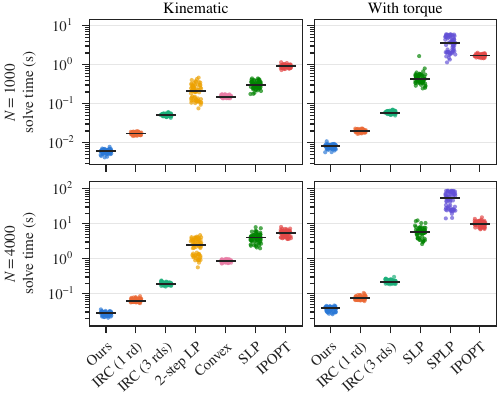}
\caption{Solve time of every instance (log scale) for $N=1000$ (top) and $N=4000$ (bottom); bars are
medians.  Two-step LP shown for \citet{chen2021scts}; \citet{fan2013lp,dong2017lp} are similar
(Table~\ref{tab:main}).}\label{fig:timing}
\end{figure}

Table~\ref{tab:main} and Fig.~\ref{fig:timing} summarize the comparison.  Our solver finishes in $6.1$--$8.3$\,ms at $N=1000$ and $28.2$--$38.5$\,ms at $N=4000$, and is the fastest method on all 240 instances.  The closest competitor, TOPP3-RA-IRC, is $1.9$--$2.9\times$ slower (median) with one round while incurring $2.3$--$3.0\%$ longer travel times (median, up to $11.5\%$); three rounds tighten its excess to $0.6$--$0.9\%$ at $5.6$--$8.5\times$ our runtime.  Even on the closest single instance ($N=4000$, torque, $J=20$), TOPP3-RA-IRC takes $1.52\times$ longer with $1.11\%$ higher travel time.  All remaining baselines are $26$--$1600\times$ slower (Table~\ref{tab:main}), and their gap widens with $N$ due to our linear per-iteration scaling.

\begin{figure}[t]
\centering
\includegraphics[width=\columnwidth]{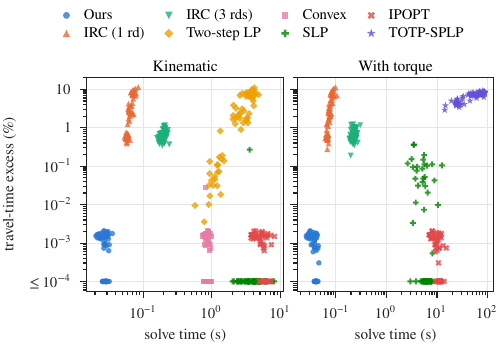}
\caption{Solve time versus travel-time excess $\Delta T$ across all instances at $N=4000$ (lower-left is better).  Values at or below $10^{-4}\%$ are plotted on the bottom axis.}\label{fig:tradeoff}
\end{figure}

\begin{figure}[t]
\centering
\includegraphics[width=\columnwidth]{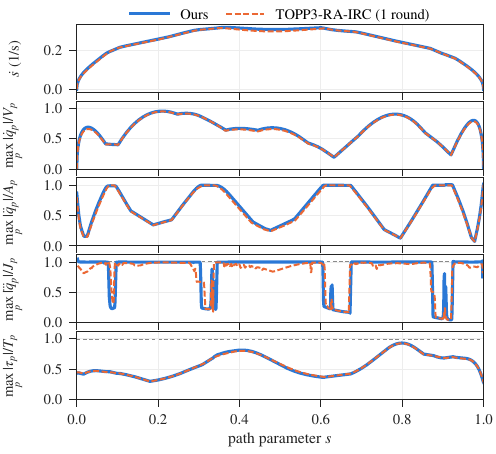}
\caption{A representative instance (torque limits, 10\,kg payload, $N=1000$, $J=20$\,rad/s$^3$): path speed and, for each constraint
family, the largest ratio to the limit over the six joints.  Our profile rides the jerk limit on long arcs where the
linearized jerk constraints of TOPP3-RA-IRC (1 round) stay below it.}\label{fig:profile}
\end{figure}

In optimality, our solver matches the best baselines up to the choice of discretization.  Against every central-factor baseline, our travel time is equal (within $2\times10^{-8}$) or shorter on all instances.  Because the shared piecewise-linear time metric is the native objective of the neighbor-mean discretization, neighbor-mean baselines (SLP, IPOPT, and Sequential) appear shorter by a median of $0.001$--$0.008\%$ (at most $0.016\%$).  Switching our solver to the neighbor-mean discretization removes this gap at only a $1.07$--$1.16\times$ solve-time overhead, while remaining $44$--$1400\times$ faster than those baselines.  Fig.~\ref{fig:tradeoff} illustrates the solve-time versus travel-time tradeoff at $N=4000$: our solutions occupy the lower-left Pareto corner alone, with only IPOPT, SLP, and the convex relaxation matching our optimality at $33$--$280\times$ the solve time.  By contrast, Fig.~\ref{fig:profile} shows why linearized-jerk baselines lose travel time: on jerk-limited segments, our profile rides the jerk ceiling tightly whereas TOPP3-RA-IRC (1 round) leaves a conservative margin.  Finally, loosening our tolerance to $\varepsilon=10^{-5}$ saves a further $10$--$15\%$ in solve time with under $10^{-5}$ relative change in travel time.

In feasibility, our solver and IPOPT satisfy every constraint of their discretization on all instances.  On the shared grid, minor violations arise from differing discretizations or inexact relaxation: TOPP3-RA-IRC exceeds acceleration (up to $3.4\%$) and torque (up to $2.7\%$) limits, SLP exceeds torque limits (up to $1.3\%$), the convex relaxation exceeds jerk by under $0.1\%$ on one $J=10$ path, and TOTP-SPLP violates the shared grid on all instances.  All such violations are removed via Lemma~\ref{lem:scaling} when computing $\Delta T$.

\subsection{Global Optimality Certification}\label{sec:exp-cert}
Table~\ref{tab:cert} summarizes the certification results across all $240$ benchmark instances.  Evaluating the certificate of Section~\ref{sec:cert} requires a single pass over the multipliers ($0.2$--$1.7$\,ms, changing total solve time by under $3\%$ median, within timing noise).  The pointwise sign test \eqref{eq:nutest} passes on $236$ of the $240$ instances ($98.3\%$).  On all $236$, the certified relative gap $(T-q)/T$ of Theorem~\ref{thm:weak} is below $10^{-6}$ (median $10^{-9}$, below $10^{-8}$ on $216$), certifying global optimality of \eqref{eq:P} to solver tolerance.  By Corollary~\ref{cor:local} in Appendix~\ref{app:cert}, every global minimizer then lies inside a band around our profile with median relative half-width $0.25\%$ across the $216$ instances with gap below $10^{-8}$ (at most $1.4\%$, and at most $7.9\%$ across all $236$).

The remaining four instances are one $J=10$ path across all four settings, where the mapped multipliers fail \eqref{eq:nutest} at $1$ ($N=1000$) or $5$ ($N=4000$) samples.  All failing samples occur around $s\approx0.924$, right after a sharp joint-$1$ reversal where active jerk switches from P- to N-side.  Re-optimizing the multipliers in a local window around the failing samples (at most $21$ samples) recovers a certified gap of $(2.7\text{--}3.6)\times10^{-7}$ on all four instances in $2.8$--$7.2$\,ms.

\begin{table}[t]
\centering
\caption{Global optimality certification ($60$ instances per setting).  Pass: instances passing \eqref{eq:nutest}; Med.\ gap and Band: median relative gap $(T-q)/T$ and localization half-width over passing instances; Max gap and $t_{\mathrm{rep}}$: worst post-repair gap across all $60$ instances and repair solve time on the failing instance.}\label{tab:cert}
\setlength{\tabcolsep}{3.0pt}
\footnotesize
\begin{tabular}{@{}l c c c c r@{}}
\toprule
Setting & Pass & Med.\ gap & Band & Max gap & $t_{\mathrm{rep}}$\,(ms)\\
\midrule
Kin., $N{=}1000$   & 59/60 & $1.2{\times}10^{-9}$ & 0.22\% & $2.7{\times}10^{-7}$ & 2.8\\
Kin., $N{=}4000$   & 59/60 & $7.7{\times}10^{-10}$ & 0.35\% & $3.6{\times}10^{-7}$ & 4.4\\
Torque, $N{=}1000$ & 59/60 & $1.4{\times}10^{-9}$ & 0.23\% & $3.3{\times}10^{-7}$ & 3.5\\
Torque, $N{=}4000$ & 59/60 & $5.2{\times}10^{-10}$ & 0.29\% & $3.6{\times}10^{-7}$ & 7.2\\
\midrule
All ($240$)        & 236/240 & $1.1{\times}10^{-9}$ & 0.26\% & $3.6{\times}10^{-7}$ & 2.8--7.2\\
\bottomrule
\end{tabular}
\end{table}

\subsection{Controlled Comparisons}\label{sec:exp-native}\label{sec:exp-orig}\label{sec:exp-fatrop}
To isolate the source of our speedups from discretization choice, implementation language, and generic sparsity exploitation, we perform three controlled comparisons.

\paragraph{Competitor's native discretization.}
We run our solver directly on the state--control discretization of TOPP3-RA-IRC (Section~\ref{sec:ext}) across all $120$ kinematic instances ($N\in\{1000,4000\}$, $V_p=\pi$\,rad/s), evaluating both methods with that discretization's own exact travel-time integral and feasibility checks (Table~\ref{tab:native}).  At $\varepsilon=10^{-3}$, our solver is faster than one-round TOPP3-RA-IRC on every instance ($1.5$--$2.1\times$ median speedup) while achieving equal or shorter travel times ($\Delta T\le 0.09\%$ vs.\ $3.1$--$3.2\%$ median).  Tightening $\varepsilon$ to $10^{-5}$ or $10^{-9}$ increases solve time by $1.7$--$2.2\times$ for near-exact optimality (median $\Delta T<10^{-4}\%$), while still beating three-round TOPP3-RA-IRC in both solve time ($2.2$--$3.8\times$ median) and travel time on all $120$ instances.

\begin{table}[t]
\centering
\caption{Comparison on the native state--control discretization of TOPP3-RA-IRC (medians over $60$ kinematic instances per grid).  $t$: solve time (ms); $\Delta T$: relative travel-time excess (\%) under that discretization's exact time integral.}\label{tab:native}
\setlength{\tabcolsep}{4.5pt}
\footnotesize
\begin{tabular}{@{}l rr rr@{}}
\toprule
& \multicolumn{2}{c}{$N=1000$} & \multicolumn{2}{c}{$N=4000$}\\
\cmidrule(lr){2-3}\cmidrule(l){4-5}
Method & $t$\,(ms) & $\Delta T$\,(\%) & $t$\,(ms) & $\Delta T$\,(\%)\\
\midrule
Ours ($\varepsilon=10^{-3}$)  & 7.7  & 0.062      & 41.6  & 0.073\\
Ours ($\varepsilon=10^{-5}$)  & 12.9 & $<10^{-4}$ & 71.6  & $<10^{-4}$\\
Ours ($\varepsilon=10^{-9}$)  & 16.6 & 0.000      & 85.4  & 0.000\\
TOPP3-RA-IRC (1 round)     & 17.2 & 3.145      & 64.6  & 3.190\\
TOPP3-RA-IRC (3 rounds)    & 51.8 & 0.278      & 191.7 & 0.467\\
\bottomrule
\end{tabular}
\end{table}

\paragraph{Public 7-DOF benchmark and Rust implementation.}
On the public 7-DOF benchmark of \citet{wang2026rddp}, our solver converges on all $100$ instances in $10.4$\,ms average solve time on one core.  On the same machine, their open-source Rust TOPP3-SOCP and TOPP3-LP solvers take $372$\,ms and $436$\,ms, respectively, making ours $36\times$ and $42\times$ faster with $0.85\%$ shorter median travel times.  A line-by-line Rust port of our solver takes $10.6$\,ms with matching travel times, confirming that our Numba implementation matches native Rust performance and that the speedup over TOPP3-SOCP and TOPP3-LP is algorithmic rather than language-dependent.

\paragraph{Structure-exploiting general OCP solver.}
We also solve \eqref{eq:P} directly with the $O(N)$ OCP solver FATROP \citep{vanroye2023fatrop} via CasADi from the same initial point, timing only the solver call.  Across all $240$ instances of Table~\ref{tab:main}, FATROP matches our travel times in similar iteration counts yet requires $30$--$42\times$ our solve time, showing over an order-of-magnitude gain from problem specialization beyond generic $O(N)$ sparsity.

\subsection{Extensions and Robustness}\label{sec:exp-endacc}\label{sec:exp-cart}\label{sec:exp-sens}
\begin{figure}[t]
\centering
\includegraphics[width=\columnwidth]{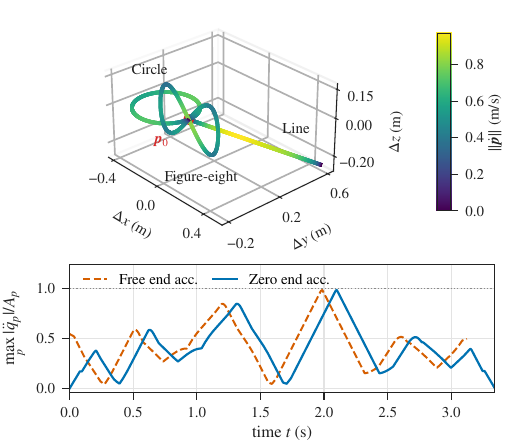}
\caption{Cartesian paths and zero endpoint acceleration ($N=1000$, $J=20$\,rad/s$^3$, torque limits with 10\,kg payload).  Top: UR10e end-effector trajectories relative to start pose $\bm{p}_0$, colored by optimized end-effector speed $\|\dot{\bm{p}}\|$ under zero endpoint acceleration.  Bottom: peak normalized joint acceleration on the figure-eight path, comparing free versus zero endpoint acceleration.}\label{fig:cartesian}
\end{figure}

We next test three practical extensions and operating regimes: zero endpoint acceleration, Cartesian paths, and varying payloads (Fig.~\ref{fig:cartesian} and Table~\ref{tab:ext}).

\paragraph{Zero endpoint acceleration.}
Using the boundary caps and closed-form end-motion extension of Section~\ref{sec:ext}, our solver succeeds on all $240$ instances of Table~\ref{tab:main} with exact zero joint acceleration at both ends (Fig.~\ref{fig:cartesian}, bottom).  End-to-end solve time increases by a median per-instance ratio of $1.10$--$1.22\times$ over free ends, while travel time increases by $7.7$--$8.5\%$ median across the four settings (Table~\ref{tab:ext}(a)).  All profiles satisfy the grid and endpoint constraints.

\paragraph{Cartesian paths.}
To test robustness under nonuniform, strongly coupled path derivatives, we evaluate three UR10e task-space paths with constant tool orientation (a line, a circle, and a figure-eight, Fig.~\ref{fig:cartesian}, top), mapped to joint space by inverse kinematics and quintic interpolation, yielding $36$ kinematic and torque instances across $N\in\{1000,4000\}$.  Our solver converges on all $36$ instances under both free and zero endpoint acceleration (Table~\ref{tab:ext}(a)), matching IPOPT to $10^{-8}$ on the $N=1000$ kinematic cases.

\paragraph{Payload sensitivity.}
Across payloads of $0$, $10$, and $12.5$\,kg at $N=1000$, our solver converges on all $180$ instances and preserves its solve time and speedups over every torque-capable baseline even when torque limits dominate (Table~\ref{tab:ext}(b)).

\begin{table}[t]
\centering
\caption{Summary of extensions and robustness.  (a)~Median solve times $t_{\mathrm{free}}$, $t_{\mathrm{zero}}$ (ms) and travel-time increase $\Delta T_{\mathrm{zero}}$ under zero endpoint acceleration.  (b)~Payload sensitivity at $N=1000$ ($60$ instances per payload): median solve time of Ours (ms) and median speedup over each torque-capable baseline.}\label{tab:ext}
\setlength{\tabcolsep}{3.0pt}
\footnotesize
\begin{tabular}{@{}l r c rrr@{}}
\toprule
\multicolumn{6}{@{}l}{\emph{(a) Zero endpoint acceleration and Cartesian paths}}\\
\midrule
Benchmark & $N$ & Conv. & $t_{\mathrm{free}}$ & $t_{\mathrm{zero}}$ & $\Delta T_{\mathrm{zero}}$\\
\midrule
Joint-space, kinematic & 1000 & 60/60 & 5.9  & 7.3  & +8.5\%\\
                       & 4000 & 60/60 & 26.8 & 31.7 & +8.0\%\\
\addlinespace[2pt]
Joint-space, torque    & 1000 & 60/60 & 7.9  & 8.8  & +8.2\%\\
                       & 4000 & 60/60 & 37.3 & 40.2 & +7.7\%\\
\midrule
Cartesian (kin.+trq.)  & 1000 & 18/18 & 6.8  & 8.1  & +9.7\%\\
                       & 4000 & 18/18 & 29.0 & 35.3 & +9.6\%\\
\bottomrule
\end{tabular}

\vspace{4pt}
\setlength{\tabcolsep}{6.0pt}
\begin{tabular}{@{}l r rrrr@{}}
\toprule
\multicolumn{6}{@{}l}{\emph{(b) Payload sensitivity ($N=1000$, $60$ per payload)}}\\
\midrule
& & \multicolumn{4}{c}{Speedup over baseline}\\
\cmidrule(l){3-6}
Payload & Ours (ms) & IRC & SLP & IPOPT & SPLP\\
\midrule
$0$\,kg    & 7.96 & $2.5\times$ & $53\times$ & $211\times$ & $438\times$\\
$10$\,kg   & 8.27 & $2.4\times$ & $54\times$ & $208\times$ & $446\times$\\
$12.5$\,kg & 8.54 & $2.3\times$ & $51\times$ & $204\times$ & $378\times$\\
\bottomrule
\end{tabular}
\end{table}

\begin{figure}[t]
\centering
\includegraphics[width=\columnwidth]{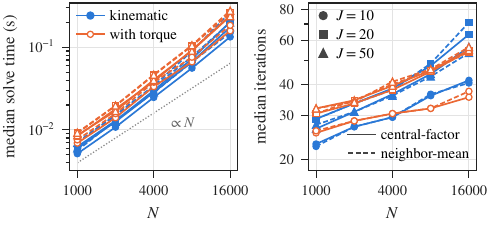}
\caption{Scaling with grid size $N$: median solve time (left) and interior-point iterations
(right) over $10$ paths, without (filled markers) and with (open markers) torque limits.  Marker shapes distinguish
$J\in\{10,20,50\}$\,rad/s$^3$; solid lines use the central-factor discretization and dashed lines the neighbor-mean one.  The dotted line has slope one.}
\label{fig:scaling}
\end{figure}

\begin{figure}[t]
\centering
\includegraphics[width=\columnwidth]{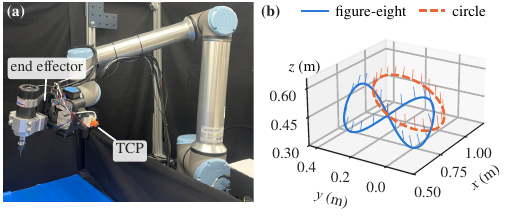}
\caption{Hardware setup: (a)~UR10e manipulator carrying a $3.06$\,kg tool head; (b)~tilted figure-eight and circle TCP paths in the robot base frame, with the tool axis drawn along each path.}\label{fig:hw-photo}
\end{figure}

\begin{figure*}[t]
\centering
\includegraphics[width=\textwidth]{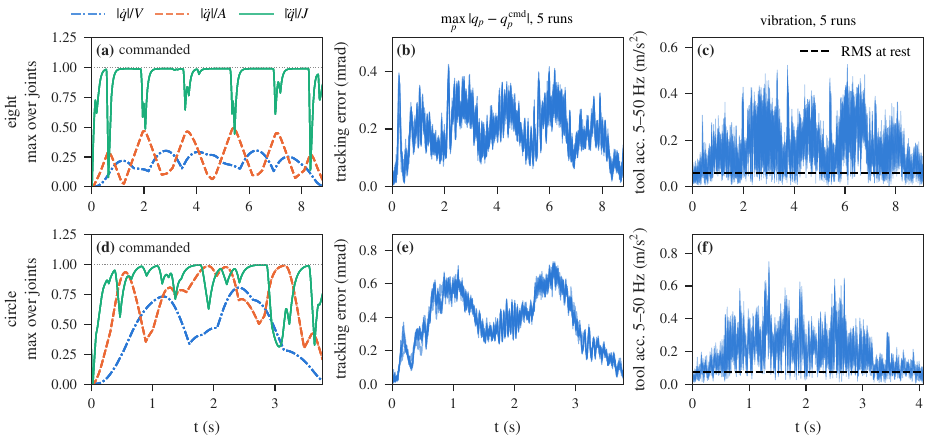}
\caption{Hardware runs on the figure-eight (a)--(c) and the circle (d)--(f).  (a), (d)~Commanded $|\dot q|/V$, $|\ddot q|/A$, and $|\dddot q|/J$ (max over joints).  (b), (e)~Tracking error $\max_p|q_p-q_p^{\mathrm{cmd}}|$.  (c), (f)~$5$--$50$\,Hz tool acceleration (dashed: rest RMS).  All panels overlay the five runs.}\label{fig:hw}
\end{figure*}

\subsection{Scaling with Grid Size}\label{sec:exp-scale}
For grid sizes $N\in\{1000,2000,4000,8000,16000\}$, we solve $10$ paths across three jerk limits, both discretizations, and with and without torque limits, fitting group medians against $\log N$ by least squares (Fig.~\ref{fig:scaling}).  Time per iteration scales as $N^{1.02}$--$N^{1.07}$, matching Lemma~\ref{lem:band}, while iteration counts grow only slowly as $N^{0.11}$--$N^{0.31}$ (from $23$--$32$ at $N=1000$ to $36$--$71$ at $N=16000$).  Total solve time therefore scales as $N^{1.13}$--$N^{1.30}$, reaching a median of $0.13$--$0.28$\,s at $N=16000$ with every constraint satisfied on all instances.

\subsection{Pick-and-Place under a Planning Budget}\label{sec:exp-pick}
We evaluate how retiming affects total pick-and-place time in simulation.  In $52$ random tasks (UR10e, $10$\,kg payload, Table~\ref{tab:main} limits), each moving over a wall with $40$ precomputed collision-free candidate paths, every method retimes candidates on one core in shortest jerk-free order within a $50$\,ms budget (including ordering) and executes its fastest profile (or waits for its first if none finishes in time).  Our solver reduces median planning-plus-motion time in every setting (Table~\ref{tab:pick}), with $83$--$95\%$ of the mean gain over one-round TOPP3-RA-IRC coming from shorter trajectories on the same path rather than trying more paths; within $50$\,ms, SLP finishes on no task and three-round TOPP3-RA-IRC fails to finish at $N=1000$ (making the $N=1000$ gain over SLP almost entirely planning time).  Profiles are used as returned; scaling to shared-grid feasibility changes our median travel times by at most $0.2\%$.

\begin{table}[t]
\centering
\caption{Simulated pick-and-place: median reduction (\%) in planning-plus-motion time achieved by our solver over each baseline ($52$ tasks, $50$\,ms budget; $J$ in rad/s$^3$).}\label{tab:pick}
\setlength{\tabcolsep}{4.5pt}
\footnotesize
\begin{tabular}{@{}l rrr rrr@{}}
\toprule
& \multicolumn{3}{c}{$N=250$} & \multicolumn{3}{c}{$N=1000$}\\
\cmidrule(lr){2-4}\cmidrule(l){5-7}
Baseline & $J{=}10$ & $20$ & $50$ & $J{=}10$ & $20$ & $50$\\
\midrule
TOPP3-RA-IRC, 1 round  & 19.2 & 11.7 & 1.8 & 20.1 & 12.3 & 1.9\\
TOPP3-RA-IRC, 3 rounds & 6.4 & 4.5 & 0.7 & 4.4 & 3.4 & 1.6\\
SLP                    & 9.3 & 9.2 & 3.6 & 31.0 & 31.5 & 31.6\\
\bottomrule
\end{tabular}
\end{table}

\subsection{Hardware Experiments}\label{sec:exp-hw}
We validate physical executability on a UR10e arm carrying a $3.06$\,kg tool head (Fig.~\ref{fig:hw-photo}).  Two collision-free 6-DOF Cartesian paths with time-varying tool orientation (a tilted $500\times250$\,mm figure-eight and a tilted $200$\,mm-radius circle) are mapped to joint-space quintic splines activating all six joints.  For safety, we use half of the UR10e velocity limits, $\bm{A}=(2,2,2,2.5,2.5,2.5)$\,rad/s$^2$, $J=1.25$\,rad/s$^3$ on the figure-eight (jerk-dominated) and $J=6.25$\,rad/s$^3$ on the circle (jerk- and acceleration-limited), and torque limits for the $3.06$\,kg payload.  Each trajectory is planned offline at $N=4000$ with zero endpoint acceleration, scaled via Lemma~\ref{lem:scaling} to eliminate inter-sample excess ($0.36\%$ and $0.03\%$ travel-time overhead), and executed five times at $500$\,Hz via \texttt{servoj} (look-ahead $100$\,ms, gain $500$).

Table~\ref{tab:hw} and Fig.~\ref{fig:hw} summarize the ten runs.  Every run completes within $0.09\%$ of the planned duration.  The commanded joint trajectory matches the plan within $3.0$ and $6.3$\,mrad and stays strictly within all limits while tightly saturating the active constraints: jerk on the figure-eight ($0.989J$) and both jerk and acceleration on the circle ($0.999J$ and $0.99A$).  Measured joint positions track the commands within $0.42$ and $0.73$\,mrad with five-run repeatability of $0.17$ and $0.53$\,mrad, while $5$--$50$\,Hz tool vibration stays at $0.19$--$0.23$\,m/s$^2$ RMS ($0.06$--$0.07$\,m/s$^2$ at rest), confirming direct executability on an industrial controller.

\begin{table}[t]
\centering
\caption{UR10e hardware results (five runs per path); tool vibration reports motion (rest) RMS.}\label{tab:hw}
\setlength{\tabcolsep}{4.5pt}
\footnotesize
\begin{tabular}{@{}lcc@{}}
\toprule
Metric & Figure-eight & Circle\\
\midrule
Planned / executed time (s) & $8.802$ / $8.804$ & $3.779$ / $3.782$\\
Peak $|\dot q^{\mathrm{cmd}}|/V$, $|\ddot q^{\mathrm{cmd}}|/A$ & $0.30$, $0.49$ & $0.81$, $0.99$\\
Peak $|\dddot q^{\mathrm{cmd}}|/J$ & $0.989$ & $0.999$\\
Max $|q^{\mathrm{cmd}}-q^{\mathrm{plan}}|$ (mrad) & $3.0$ & $6.3$\\
Tracking $|q-q^{\mathrm{cmd}}|$, max / RMS (mrad) & $0.42$ / $0.12$ & $0.73$ / $0.23$\\
Five-run repeatability (mrad) & $0.17$ & $0.53$\\
Tool vibration, $5$--$50$\,Hz (m/s$^2$) & $0.19$ ($0.06$) & $0.23$ ($0.07$)\\
\bottomrule
\end{tabular}
\end{table}

\subsection{Comparison with a Concurrent GPU Solver}\label{sec:exp-gpu}
We also compare with TimeOpt, the GPU path-timing solver of cuRoboV2-Fast \citep{sundaralingam2026curobov2fast}, using its released code with default solver settings ($32$ timing controls, $10$ iterations).  The test set consists of $22\,176$ Franka paths recorded by running the released cuRoboV2-Fast planning benchmark (no payload and $3$\,kg), under identical limits and with the constant first span of each path removed for both methods.  We use a GPU variant of our banded interior-point solver ($N=252$; implementation differences detailed in Section~S3 of the Supplementary Material).  Our trajectories are shorter on every path (median $1.0$--$1.1\%$).  On an RTX 3070 Ti Laptop GPU, mean call time including sampling is $1.1\times$ faster for single paths ($0.48$--$0.50$ vs.\ $0.53$--$0.56$\,ms) and $1.8$--$1.9\times$ faster for batches of $64$ ($4.5$--$4.7$ vs.\ $8.4$--$8.6$\,ms), directly benefiting parallel evaluation of candidate paths in GPU motion planning; however, on the slowest $1\%$ of single paths (99th percentile), our time is slightly higher ($0.74$--$0.76$ vs.\ $0.65$--$0.67$\,ms).

\subsection{Discussion and Limitations}\label{sec:disc-lim}
Like all grid-based methods, \eqref{eq:P} enforces constraints at the grid nodes; between nodes, an interpolated cubic B-spline trajectory can slightly exceed the jerk limit near active-constraint switches and path endpoints.  For piecewise-polynomial paths, this continuous-time excess can be bounded a posteriori via Bernstein polynomial bounds \citep{farouki2012bernstein} in $0.8$--$3.4$\,ms and removed by Lemma~\ref{lem:scaling} scaling.  Across the $240$ benchmark instances, the peak inter-sample exceedance is $3.7$--$4.2\%$ median ($4.3\%$ max) and scaling adds $1.23$--$1.37\%$ median travel time ($2.28\%$ max).  Thus, while the certificate proves optimality of the discretized problem \eqref{eq:P}, continuous-time feasibility is controlled separately via grid refinement or a posteriori scaling.

Its main theoretical limitation is that whenever the pointwise sign test \eqref{eq:nutest} fails, local-window multiplier repair is needed to tighten the dual bound; if the conic relaxation \eqref{eq:R} itself has a nonzero gap at the optimum, the dual bound is limited by that relaxation gap.

\section{Conclusion}\label{sec:concl}
We presented a unified framework for discretized jerk- and torque-limited time-optimal path parameterization in the squared path speed, organized around the fact that every constraint couples at most three consecutive samples.  Order-theoretically, all constraints except the upper and non-regular jerk bounds form a lattice with a unique greatest element that bounds every feasible profile and provides a strictly feasible warm start.  Algebraically, the same three-sample coupling yields a pentadiagonal reduced Newton system, enabling a primal--dual interior-point method to solve the nonconvex problem directly, without linearizing jerk, at linear cost per iteration.  Finally, the Lagrangian dual of a conic relaxation decouples into closed-form one-dimensional problems, certifying global optimality in a single pass whenever a nondegenerate KKT point attains the relaxation bound.

Across kinematic and torque-limited CPU benchmarks spanning 6-DOF and 7-DOF arms and varying payloads, our solver achieves equal or shorter travel times under the same discretization while being the fastest method on every shared-grid instance, certifies all 240 six-axis instances directly or via local repair, and extends reliably to Cartesian paths, zero endpoint accelerations, budgeted pick-and-place replanning, and GPU execution.  Hardware runs on a UR10e manipulator further confirm that the planned profiles execute directly on an industrial controller with limit-compliant commands and with sub-milliradian measured-to-command tracking accuracy.  Future work will explore integrating this framework into online replanning and joint path--timing optimization, as well as extending the banded solver to higher-order (e.g., snap) and torque-rate constraints.

\appendix
\section{Exactness Characterization and Solution Localization}\label{app:cert}

\begin{theorem}[Characterization]\label{thm:char}
Let $\bm{U}=\bm{B}$ and let $\bm{b}$ be feasible for \eqref{eq:P} with $b_i>0$ for $i\in\I$.  Multipliers $(\bm{z},\bm{\zeta})$ satisfy the KKT
conditions of \eqref{eq:P} at $\bm{b}$ together with \eqref{eq:nutest} if and only if $(\bm{y},\bm{\lambda},\bm{\zeta},\bm{\nu})$, with
$(\bm{y},\bm{\lambda})$ given by \eqref{eq:map} and $\bm{\nu}$ by \eqref{eq:nutest}, satisfy the KKT conditions of \eqref{eq:R} at
$(\bm{b},h/\sqrt{\bm{b}})$, where $\nu_i$ is the multiplier of $t_i\ge h/\sqrt{b_i}$.  Consequently, under
Assumption~\ref{ass:path}, for a KKT point $\bm{b}$ of \eqref{eq:P} the following are equivalent:
(i) $(\bm{b},h/\sqrt{\bm{b}})$ solves \eqref{eq:R}, i.e., $\mathrm{val}\eqref{eq:R}=T(\bm{b})$;
(ii) some vector of KKT multipliers of \eqref{eq:P} at $\bm{b}$ satisfies \eqref{eq:nutest}.
If, in addition, the gradients of the active constraints of \eqref{eq:P} at $\bm{b}$ are linearly independent, the
multipliers are unique, and \eqref{eq:nutest} holds if and only if $\mathrm{val}\eqref{eq:R}=T(\bm{b})$.
\end{theorem}
\begin{proof}
At $\bm{t}=h/\sqrt{\bm{b}}$ a jerk constraint of \eqref{eq:R} equals the corresponding constraint of \eqref{eq:P} times
$J_p/\sqrt{b_i}>0$, and the remaining constraints coincide, so complementarity and the signs of $(\bm{y},\bm{\lambda},\bm{\zeta})$
agree in both problems; the constraint $t_i\ge h/\sqrt{b_i}$ is active, so its multiplier only needs $\nu_i\ge0$.
Stationarity of \eqref{eq:R} in $t_i$ is the definition \eqref{eq:nutest} of $\nu_i$, and stationarity in $b_i$ reads
$-\nu_ih/(2b_i^{3/2})+\eta_i+\zeta_i/B_i=0$, which is the stationarity condition of \eqref{eq:P} obtained in the proof
of Theorem~\ref{thm:exact}.  This proves the correspondence.  (ii)$\Rightarrow$(i) holds because \eqref{eq:R} is
convex, so its KKT conditions are sufficient.  (i)$\Rightarrow$(ii): \eqref{eq:R} satisfies Slater's condition (take
$\bm{b}=\alpha\hat{\bm{b}}$ with $\hat{\bm{b}}>\bm{0}$ on $\I$, $\alpha>0$ small, and $\bm{t}$ large; the torque constraints are strict by
Assumption~\ref{ass:path}), so KKT multipliers exist at every solution, and they map back to \eqref{eq:P}.
\end{proof}

\begin{corollary}[Localization and Uniqueness]\label{cor:local}
Let $\bm{y},\bm{\lambda}\ge\bm{0}$ with $\nu_i\ge0$ for every $i$, let $\bm{b}$ be feasible for \eqref{eq:P}, and let
$\Delta=T(\bm{b})-q(\bm{y},\bm{\lambda})$ and $\psi_i(x)=\nu_ih\,x^{-1/2}+\eta_ix$.  Every feasible $\bm{b}'$ with $T(\bm{b}')\le T(\bm{b})$, in
particular every global minimizer of \eqref{eq:P}, satisfies
\begin{equation}\label{eq:local}
  \sum_{i\in\I}\bigl(\psi_i(b'_i)-\varphi_i\bigr)\le\Delta,\qquad \psi_i(b'_i)-\varphi_i\ge0\ \ \text{for all } i,
\end{equation}
so that $b'_i$ lies in the interval $\{x\in(0,U_i]:\psi_i(x)\le\varphi_i+\Delta\}$.  If $\Delta=0$ and
$(\nu_i,\eta_i)\ne(0,0)$ for every $i$, then $\bm{b}$ is the unique global minimizer of \eqref{eq:P}.
\end{corollary}
\begin{proof}
The point $(\bm{b}',h/\sqrt{\bm{b}'})$ is feasible for \eqref{eq:R}, so, as in the proof of Theorem~\ref{thm:weak},
$T(\bm{b}')\ge\mathcal L(\bm{b}',h/\sqrt{\bm{b}'})$, and $\mathcal L(\bm{b}',h/\sqrt{\bm{b}'})-q(\bm{y},\bm{\lambda})=\sum_i(\psi_i(b'_i)-\varphi_i)$,
in which every term is nonnegative by the definition of $\varphi_i$.  This gives \eqref{eq:local}; the set is an interval because
$\psi_i$ is convex.  If $\Delta=0$, then $b'_i$ and $b_i$ both minimize $\psi_i$ on $(0,U_i]$, and the minimizer is
unique because $\psi_i$ is strictly convex for $\nu_i>0$ and strictly monotone for $\nu_i=0\ne\eta_i$.
\end{proof}
For a small gap $\Delta$, expanding $\psi_i$ to second order around an interior minimum $b_i$ (where $\psi_i''(b_i)=\tfrac34\nu_ih\,b_i^{-5/2}$) gives a relative half-width of approximately $\sqrt{8\Delta/(3\nu_ih\,b_i^{-1/2})}$ for the localization interval $\{x\in(0,U_i]:\psi_i(x)\le\varphi_i+\Delta\}$.

\section*{Author Contributions}
\begin{refsize}
\noindent\textbf{Yongxue Chen:} Conceptualization, Methodology, Software, Validation, Formal analysis, Investigation, Data curation, Writing -- original draft, Writing -- review \& editing, Visualization.
\textbf{Ye Ding:} Conceptualization, Methodology, Resources, Supervision, Writing -- review \& editing.
\end{refsize}

\section*{Statements and Declarations}
\begin{refsize}
\noindent\textbf{Ethical considerations.} Not applicable.  This study does not involve human participants or animal subjects.

\noindent\textbf{Consent to participate.} Not applicable.

\noindent\textbf{Consent for publication.} Not applicable (no identifiable human participant data); all authors consent to the publication of this manuscript.

\noindent\textbf{Declaration of conflicting interests.} The authors declared no potential conflicts of interest with respect to the research, authorship, and/or publication of this article.

\noindent\textbf{Funding statement.} The authors received no financial support for the research, authorship, and/or publication of this article.

\noindent\textbf{Data availability.} The source code and benchmark scripts are publicly available under the GNU General Public License v3.0 (GPL-3.0) at \codeurl, and the GPU benchmark paths are generated from the released cuRoboV2-Fast suite.

\noindent\textbf{Use of generative AI.} During the preparation of this work, the authors used Google Gemini for English language polishing and \LaTeX{} formatting, and Anthropic Claude Opus to assist with software implementation and plotting scripts; generative AI was not used to independently derive or prove theoretical results.  Because generative AI tools can produce inaccurate phrasing, coding defects, or mathematical errors, all outputs were rigorously verified by the authors: all theoretical proofs were derived and checked line by line by the authors; all code and experimental data were executed by the authors and validated through constraint checks, dual optimality certificates, and cross-checks against third-party reference solvers; and all text and figures were reviewed word by word by the authors, who take full responsibility for the content of the published article.

\noindent\textbf{Supplemental material.} Supplemental material for this article (Sections~S1--S3: proof of Lemma~\ref{lem:monotone}, lattice computation and counterexample, extensions, and GPU variant details) is included at the end of this document.
\end{refsize}

\begin{refsize}

\end{refsize}

\clearpage
\onecolumn
\setcounter{section}{0}
\setcounter{equation}{0}
\setcounter{table}{0}
\setcounter{figure}{0}
\setcounter{proposition}{0}
\renewcommand{\thesection}{S\arabic{section}}
\renewcommand{\theHsection}{S\arabic{section}}
\renewcommand{\theequation}{S\arabic{equation}}
\renewcommand{\theHequation}{S\arabic{equation}}
\renewcommand{\thetable}{S\arabic{table}}
\renewcommand{\theHtable}{S\arabic{table}}
\renewcommand{\thefigure}{S\arabic{figure}}
\renewcommand{\theHfigure}{S\arabic{figure}}
\renewcommand{\theproposition}{S\arabic{proposition}}
\renewcommand{\theHproposition}{S\arabic{proposition}}

\begin{center}
{\Large\bfseries Supplementary Material\par}
\vspace{4pt}
{\large Fast Jerk-Limited Time-Optimal Path Parameterization with Global Optimality Certificates\par}
\vspace{4pt}
{\normalsize Yongxue Chen and Ye Ding\par}
\end{center}
\vspace{6pt}

\noindent This supplementary material provides the proof of Lemma~\ref{lem:monotone}, the P-side stall counterexample, and greatest-element computation details (Section~\ref{supp:oracle}), the algorithmic details of the three extensions (Section~\ref{supp:ext}), and the implementation differences of the GPU solver variant (Section~\ref{supp:gpu}).  Section, equation, lemma, theorem, and algorithm numbers without an ``S'' prefix refer to the main paper.

\section{Lattice Structure: Monotone Bounds, P-Side Obstruction, and Greatest-Element Computation}\label{supp:sla}\label{supp:oracle}
This section provides the proof of Lemma~\ref{lem:monotone}, the P-side stall counterexample for Section~\ref{sec:structure}, and details on computing the greatest element $\bar{\bm{b}}$ of $\mathcal S$ (Theorem~\ref{thm:lattice}) and the warm start of Algorithm~\ref{alg:ipm}.  Throughout, $\bm{\Phi}$ denotes the monotone map of Section~\ref{sec:oracle}, and all vector inequalities are componentwise.

\subsection{Proof of Lemma~\ref{lem:monotone} (Monotone Upper Bounds)}\label{supp:monotone}
\begin{proof}[Proof of Lemma~\ref{lem:monotone}]
We verify the three cases in turn.

\emph{1) Velocity:} The bound $b_i\le B_i$ is a constant upper bound.

\emph{2) Acceleration and torque:} Dropping $(i,p)$ and assuming $a^+>0\ge a^-$ without loss of generality (the
opposite sign is symmetric), the upper bound $a^+b_{i+1}+a^-b_i\le A$ gives $b_{i+1}\le (A-a^-b_i)/a^+$, which is
nondecreasing in $b_i$ since $-a^-/a^+\ge 0$.  The lower bound $a^+b_{i+1}+a^-b_i\ge -A$ gives
$b_i\le (A+a^+b_{i+1})/(-a^-)$ if $a^-<0$ (nondecreasing in $b_{i+1}$), and holds trivially for $\bm{b}\ge \bm{0}$ if $a^-=0$.
Torque constraints follow identically with the constant offset $\gamma_{i,p}$.

\emph{3) Regular N-side jerk:} Drop the subscripts $(i,p)$ so that $c^->0$ and $c^+>0$.  If $c^0\ge 0$ or $b_i=0$, then
$\sqrt{b_i}\,\ell_{i,p}(\bm{b})\ge 0\ge -J$ holds trivially for all $\bm{b}\ge \bm{0}$.  Otherwise, $c^0<0$ and $b_i>0$; dividing by
$\sqrt{b_i}$ and rearranging gives
\begin{equation}\label{eq:gfun}
  \sqrt{b_i}\,\ell_{i,p}(\bm{b})\ge -J
  \;\iff\;
  g(b_i)\le c^-b_{i-1}+c^+b_{i+1},
\end{equation}
where
\begin{equation}
  g(x)=-c^0\, x-\frac{J}{\sqrt{x}},\qquad x>0.
\end{equation}
Because $-c^0>0$ and $J>0$, both terms of $g(x)$ are strictly increasing on $(0,\infty)$; thus $g$ is continuous,
strictly increasing, and maps $(0,\infty)$ onto $\R$, so its inverse $g^{-1}:\R\to(0,\infty)$ exists and is strictly
increasing.  Hence \eqref{eq:gfun} is equivalent to
\begin{equation}
  b_i\;\le\;g^{-1}\bigl(c^-b_{i-1}+c^+b_{i+1}\bigr),
\end{equation}
whose right-hand side is nondecreasing in both $b_{i-1}$ and $b_{i+1}$ since $g^{-1}$ is increasing and $c^-,c^+>0$.
\end{proof}

\subsection{P-Side Stall Counterexample}
A natural way to exploit Theorem~\ref{thm:lattice} is to handle each active P-side constraint by freezing all but one of the samples that push it upward, turning it into a monotone upper bound, and iterating greatest elements.  We call this a \emph{monotone inner approximation}: at an iterate $\bm{b}^k$, each P-side constraint $G(\bm{b})=\sqrt{b_i}\,\ell_{i,p}(\bm{b})/J_p\le1$ is replaced by fixing all ``pushers'' (samples with $\partial G/\partial b_j>0$ at $\bm{b}^k$) except one at their current values, and $\bm{b}^{k+1}$ is taken as the greatest element of the resulting lattice.  Because $\bm{b}^k$ belongs to this lattice, $\bm{b}^{k+1}\ge \bm{b}^k$: no sample ever decreases.

\begin{proposition}\label{prop:sla}
A monotone inner approximation can stop at a point that is not a KKT point of \eqref{eq:P}.
\end{proposition}
\begin{proof}
Consider three samples $\bm{b}=(x,w,y)\in[0,1]^3$ (velocity bound $1$), one two-sided jerk constraint centered at $w$ with $c^-=c^+=1$, $c^0=-1$, $J=\tfrac12$, i.e., $-\tfrac12\le G(\bm{b})=\sqrt w\,(x-w+y)\le\tfrac12$, and the objective $f(\bm{b})=x^{-1/2}+w^{-1/2}+y^{-1/2}$ ($h=1$).

\emph{Greatest element and start.}  The relaxed set consists of $[0,1]^3$ and the N-side; $(1,1,1)$ satisfies the N-side ($G=1$), so $\bar{\bm{b}}=(1,1,1)$, which violates the P-side.  Scaling via Lemma~\ref{lem:scaling} at its limiting factor $1$ yields $\bm{b}^0=\theta\bar{\bm{b}}$ with $\theta=(1/2)^{2/3}$, where $G(\bm{b}^0)=\theta^{3/2}=\tfrac12$ (active P-side); the argument below is unchanged for a slightly smaller strictly feasible factor.

\emph{First step.}  At $\bm{b}^0$, $\partial G/\partial x=\partial G/\partial y=\sqrt w>0$ (pushers) and $\partial G/\partial w=(x+y-3w)/(2\sqrt w)<0$.  Freeing $y$ and freezing $x=\theta$ gives $y\le Y(w):=\tfrac1{2\sqrt w}+w-\theta$, which is increasing in $w$ for $w>4^{-2/3}\approx0.40$ (a monotone upper bound).  Its greatest element is $\bm{b}^1=(\theta,1,\tfrac32-\theta)\approx(0.630,1,0.870)$, with $G(\bm{b}^1)=\tfrac12$ and $f(\bm{b}^1)=3.3320$.  Along the step $\partial G/\partial w<0$, so the frozen constraint is a valid inner approximation and $\bm{b}^1$ is feasible.

\emph{Stall.}  At $\bm{b}^1$, the pushers remain $x$ and $y$.  Freeing $x$ allows $x\le\tfrac12+1-(\tfrac32-\theta)=\theta$; freeing $y$ allows $y\le\tfrac32-\theta$; and $w=1$ is at its upper bound.  Hence $\bm{b}^{k}=\bm{b}^1$ for all $k\ge1$.

\emph{Not KKT.}  The active constraints at $\bm{b}^1$ are the P-side and $w\le1$.  Stationarity in $(x,y)$ requires $\partial f/\partial x:\partial f/\partial y=\partial G/\partial x:\partial G/\partial y=1:1$, i.e., $x=y$, whereas $x=\theta\ne\tfrac32-\theta=y$ (the multipliers implied by $x$ and $y$ differ: $1.000$ vs.\ $0.616$).

\emph{Optimum.}  For any $w\in(0,1]$, the P-side gives $x+y\le\sigma(w):=\min\{2,\tfrac1{2\sqrt w}+w\}$.  By convexity and symmetry of $x^{-1/2}+y^{-1/2}$, the optimum at fixed $w$ has $x=y=\sigma(w)/2$ with value $\phi(w)=w^{-1/2}+2\sqrt{2/\sigma(w)}$.  At $w=1$, $\sigma(1)=\tfrac32$ and $\phi(1)=3.3094$.  For $w<1$, either $\sigma(w)\le\tfrac32$ (giving $\phi(w)>\phi(1)$) or $\tfrac1{2\sqrt w}+w>\tfrac32$ (forcing $w<0.14$ and $\phi(w)\ge w^{-1/2}+2>4.6$).  Thus $\bm{b}^\star=(\tfrac34,1,\tfrac34)$ is optimal with $f^\star=3.3094$ (N-side satisfied), making the stall point $0.68\%$ suboptimal.
\end{proof}

Reaching $\bm{b}^\star$ from $\bm{b}^1$ requires simultaneously increasing $x$ and decreasing $y$, an exchange between two pushers of the same constraint that a nondecreasing scheme cannot perform, whereas a coupled Newton step can.  Thus monotonicity alone does not guarantee convergence to a KKT point (even though $\bm{b}^\star\ge \bm{b}^0$ componentwise).

\subsection{Freezing the Jerk Factor and Single-Axis Hull}
For $b_i>0$, a regular N-side constraint reads $\ell_{i,p}(\bm{b})\ge -J_p/\sqrt{b_i}$.  Replacing the nonlinear right-hand side by a fixed reference profile $\bm{\rho}>\bm{0}$ gives the \emph{frozen constraint}
\begin{equation}\label{eq:frozen}
  c^-_{i,p}b_{i-1}+c^0_{i,p}b_i+c^+_{i,p}b_{i+1}\;\ge\;-r_{i,p},\qquad r_{i,p}=\frac{J_p}{\sqrt{\rho_i}}.
\end{equation}
With $c^\pm_{i,p}>0>c^0_{i,p}$, \eqref{eq:frozen} is the affine monotone upper bound $b_i\le(c^-_{i,p}b_{i-1}+c^+_{i,p}b_{i+1}+r_{i,p})/(-c^0_{i,p})$.  For $\bm{\rho}>\bm{0}$ and a cap $\bm{w}\ge\bm{0}$, let $\mathcal S(\bm{\rho},\bm{w})$ denote the set obtained from $\mathcal S$ by replacing every regular N-side constraint with \eqref{eq:frozen} and adding $\bm{b}\le \bm{w}$.  By the argument of Theorem~\ref{thm:lattice}, $\mathcal S(\bm{\rho},\bm{w})$ is closed under $\vee$ and, when nonempty, admits a unique greatest element $\bm{G}(\bm{\rho},\bm{w})$.

\begin{lemma}[Bracketing]\label{lem:bracket}
Let $\bm{u}\ge\bar{\bm{b}}$, $\bm{v}=\bm{G}(\bm{u},\bm{u})$, and $\bm{u}'=\bm{G}(\bm{v},\bm{u})$.  Then $\bm{v}\in\mathcal S$ and $\bm{v}\le\bar{\bm{b}}\le \bm{u}'\le \bm{u}$.
\end{lemma}
\begin{proof}
Since $\bm{0}\in\mathcal S(\bm{u},\bm{u})$, $\bm{v}$ exists and $\bm{v}\le \bm{u}$.  Wherever $v_i>0$, $v_i\le u_i$ implies $-J_p/\sqrt{v_i}\le -J_p/\sqrt{u_i}$, so \eqref{eq:frozen} with $\bm{\rho}=\bm{u}$ implies the true constraint; where $v_i=0$, it holds trivially.  Because all other constraints of $\mathcal S$ belong to $\mathcal S(\bm{u},\bm{u})$, $\bm{v}\in\mathcal S$ and hence $\bm{v}\le\bar{\bm{b}}$.  Conversely, wherever $\bar b_i>0$, $\bar b_i\ge v_i$ gives $-J_p/\sqrt{\bar b_i}\ge -J_p/\sqrt{v_i}$, so $\bar{\bm{b}}$ satisfies \eqref{eq:frozen} with $\bm{\rho}=\bm{v}$; combined with $\bar{\bm{b}}\le \bm{u}$, this yields $\bar{\bm{b}}\in\mathcal S(\bm{v},\bm{u})$ and thus $\bar{\bm{b}}\le \bm{u}'\le \bm{u}$.
\end{proof}

Starting from the velocity--acceleration upper bound $\bm{u}^{(0)}\ge\bar{\bm{b}}$ (one forward--backward pass) and $\bm{v}^{(0)}=\bm{0}$, iterating Lemma~\ref{lem:bracket} produces nested bounds
\begin{align}
  \bm{v}^{(k)}&=\bm{G}\bigl(\bm{u}^{(k-1)},\bm{u}^{(k-1)}\bigr)\vee \bm{v}^{(k-1)},\\
  \bm{u}^{(k)}&=\bm{G}\bigl(\bm{v}^{(k)},\bm{u}^{(k-1)}\bigr),
\end{align}
with $\bm{v}^{(k)}\in\mathcal S$ nondecreasing, $\bm{u}^{(k)}$ nonincreasing, and $\max_i(u^{(k)}_i-v^{(k)}_i)$ certifying the accuracy of both.

For a maximal run $i=s,\dots,t$ of consecutive regular frozen constraints of one axis $p$ (dropping index $p$), let $\bm{\phi}>\bm{0}$ satisfy the homogeneous recurrence
\begin{equation}\label{eq:phirec}
  c^-_i\phi_{i-1}+c^0_i\phi_i+c^+_i\phi_{i+1}=0,\qquad i=s,\dots,t,
\end{equation}
computed by forward substitution from $\phi_{s-1}=1/q'^2_{s-1}$, $\phi_s=1/q'^2_s$ (splitting the run wherever $\phi_i$ would become nonpositive).  Substituting $b_i=\phi_iy_i$ and eliminating $c^0_i$ via \eqref{eq:phirec} gives $\alpha_i(y_{i-1}-y_i)+\beta_i(y_{i+1}-y_i)\ge -r_i$ with $\alpha_i=c^-_i\phi_{i-1}>0$ and $\beta_i=c^+_i\phi_{i+1}>0$.  Choosing abscissae $z_{s-1}<z_s<\dots<z_{t+1}$ with $\Delta z_{i+1}/\Delta z_i=\alpha_i/\beta_i$ ($\Delta z_i=z_i-z_{i-1}$) and slopes $\sigma_i=(y_i-y_{i-1})/\Delta z_i$, each constraint becomes
\begin{equation}
  \kappa_i\,(\sigma_{i+1}-\sigma_i)\;\ge\;-r_i,\qquad \kappa_i=\beta_i\Delta z_{i+1}>0,
\end{equation}
bounding the slope change from below by $-\gamma_i=-r_i/\kappa_i$.  Defining the piecewise-linear function $Q$ with $Q_{s-1}=0$, zero initial slope, and slope increments $\gamma_i$, the run holds if and only if $(z_i,y_i+Q_i)$ are in convex position.  Given caps $y_i\le\bar y_i$, the greatest feasible $\bm{y}$ is therefore obtained in $O(N)$ via one stack-based lower convex hull of $(z_i,\bar y_i+Q_i)$: $y_i=\max\{0,\min\{\bar y_i,\mathrm{hull}_i-Q_i\}\}$ (clipping at zero preserves feasibility since $b_i=0$ satisfies constraint $i$ and relaxes neighbors $i\pm1$).

\subsection{Multi-Axis Policy Iteration and Warm Start}
In $\mathcal S(\bm{\rho},\bm{w})$, every constraint has the affine form $b_i\le U_k(\bm{b})=d^-_kb_{i-1}+d^+_kb_{i+1}+e_k$ with $d^\pm_k\ge0$, and $\bm{G}=\bm{G}(\bm{\rho},\bm{w})$ is the greatest fixed point of $\Phi_{\bm{\rho}}(\bm{b})_i=\min_kU_k(\bm{b})$.  Because alternating per-axis sweeps propagate multi-axis coupling slowly, we compute $\bm{G}$ by policy iteration from above: given $\bm{b}^{(t)}\ge \bm{G}$, select at each sample the binding constraint $\pi_i\in\arg\min_kU_k(\bm{b}^{(t)})$ and solve the tridiagonal system $(\bm{I}-\bm{D}_\pi)\,\bm{x}=\bm{e}_\pi$, where $\bm{D}_\pi\ge\bm{0}$ collects $d^\pm$ of the selected constraints.  Whenever $\bm{I}-\bm{D}_\pi$ is a nonsingular M-matrix, $(\bm{I}-\bm{D}_\pi)^{-1}\ge\bm{0}$ and $(\bm{I}-\bm{D}_\pi)\bm{G}\le \bm{e}_\pi$ imply $\bm{G}\le \bm{x}$, so $\bm{b}^{(t+1)}=\min\{\bm{x},\bm{b}^{(t)},\bm{\Phi}_{\bm{\rho}}(\bm{b}^{(t)})\}$ remains an upper bound and converges to $\bm{G}$ when the policy stabilizes.  During Thomas elimination, any row whose pivot falls below a small threshold is replaced by $x_i=b^{(t)}_i$, maintaining positive pivots (the M-matrix condition) and $\bm{x}\ge \bm{G}$.  Each step costs $O(Nm)$; one initial monotone sweep roughly halves the number of policy steps.

For Algorithm~\ref{alg:ipm}, only a strictly feasible warm start is needed, not exact $\bar{\bm{b}}$.  We run one round of Lemma~\ref{lem:bracket} (omitting non-regular reversal constraints and torque constraints from the hull pass, which can only enlarge $\bm{u}^{(1)}$) and apply Lemma~\ref{lem:scaling} across all constraints of \eqref{eq:P}, including P-side jerk and torque, to obtain strict feasibility in one pass.  Because exact policy-iteration steps can grow with $N$, for $N>1000$ we compute $\bm{u}^{(1)}$ on a fixed $500$-sample grid, linearly interpolate to the fine grid, cap by $\bm{B}$, and apply Lemma~\ref{lem:scaling}, keeping initialization cost at $O(Nm)$ plus a constant while changing interior-point iterations by $0$--$10$.

\section{Extensions: Other Discretizations and Boundary Conditions}\label{supp:ext}
This section details the three extensions summarized in Section~\ref{sec:ext}.

\subsection{Neighbor-Mean Discretization}
Replacing the central factor $\sqrt{b_i}$ in \eqref{eq:djerk} with $\sqrt{(b_{i-1}+b_{i+1})/2}$ and the objective with trapezoidal time $\sum_{i\in\I_0}\allowbreak 2h/(\sqrt{b_i}+\sqrt{b_{i+1}})$ yields a discretization common in the literature.  Every constraint still couples at most three consecutive samples, the objective Hessian becomes tridiagonal, and the reduced matrix \eqref{eq:reduced} remains pentadiagonal, so Algorithm~\ref{alg:ipm} applies verbatim at $O(Nm)$ per iteration.  Although the lattice property of Theorem~\ref{thm:lattice} does not carry over (the factor $J_p/\sqrt{(b_{i-1}+b_{i+1})/2}$ decreases in $b_{i\pm1}$), the frozen-factor pass of Section~\ref{supp:oracle} plus scaling still supplies a warm start.  The certificate of Section~\ref{sec:cert} relies on the central factor $\sqrt{b_i}$ and is specific to Section~\ref{sec:disc}.

\subsection{State--Control Discretization}
Reachability-based methods \citep{dio2025topp3,wang2026rddp} use nodal states $x_1=\dot s^2/2$, $x_2=\ddot s$ and piecewise-constant control $u_i=\dddot s/\dot s$ obeying $x_{1,i+1}=x_{1,i}+hx_{2,i}+\tfrac12h^2u_i$ and $x_{2,i+1}=x_{2,i}+hu_i$, imposing jerk limits at both ends of each segment.  Eliminating $u_i=(x_{2,i+1}-x_{2,i})/h$ leaves linear equalities
\begin{equation}
  x_{1,i+1}-x_{1,i}-\tfrac{h}{2}\bigl(x_{2,i}+x_{2,i+1}\bigr)=0,
\end{equation}
while every inequality couples at most two adjacent stages.  With equality multipliers $\bm{y}$, Newton's method solves the regularized KKT system
\begin{equation}
\begin{pmatrix} \bm{H} & \bm{E}^\T\\ \bm{E} & -\delta\bm{I}\end{pmatrix}
\begin{pmatrix}\Delta\bm{x}\\ \Delta\bm{y}\end{pmatrix}=-\begin{pmatrix} \bm{g}\\ \bm{e}\end{pmatrix},
\end{equation}
where $\delta=10^{-12}$ ensures quasi-definiteness once $\bm{H}$ is regularized to be positive definite.  Interleaving unknowns stage by stage as $(x_{1,i},x_{2,i},y_i)$ gives bandwidth~$4$, solved in $O(N)$ via pivoting-free banded $\bm{L}\bm{D}\bm{L}^\T$ with inertia verification (exact $N$ negative pivots) and two iterative-refinement steps.  Each segment's travel time $\int ds/\sqrt{2x_1(s)}$ is integrated by Gauss--Legendre quadrature, using $s=h\xi^2$ on the two end segments to remove the boundary singularity.  The per-iteration cost remains $O(Nm)$.

\subsection{Zero Endpoint Acceleration}\label{supp:ext-endacc}
Since $b(0)=0$, joint acceleration at $s=0$ is $q_p'(0)b'(0)/2$, so vanishing joint acceleration requires $b'(0)=0$ whenever $q_p'(0)\neq0$.  Starting from rest with zero acceleration and $|\dddot q_p|\le J_p$, a joint displaces at most $J_pt^3/6$ with speed at most $J_pt^2/2$.  Eliminating $t$ at displacement $|q_p'(0)|h$ gives the leading-order cap
\begin{equation}\label{eq:endcap}
  b_1\;\le\;\frac{6^{4/3}}{4}\,\min_p\Bigl(\frac{J_p}{|q_p'(0)|}\Bigr)^{2/3}h^{4/3},
\end{equation}
with an analogous cap on $b_{N-1}$ using $\bm{q}'(1)$.  Lowering $B_1$ and $B_{N-1}$ enforces \eqref{eq:endcap} without altering any constraint or the uniform objective \eqref{eq:dobj}, preserving both Algorithm~\ref{alg:ipm} and the certificate for the resulting discrete problem; consistent with $b\propto s^{4/3}$ near the ends, the warm start is additionally capped by the $s^{4/3}$ envelope, and the executed end-segment time is evaluated from the closed-form bridge below.

Because a polynomial spline in $s$ with $b'(0)=0$ yields infinite travel time, the cap \eqref{eq:endcap} alone is insufficient: we execute $[0,h]$ with a closed-form motion $s(t)$ ($s(0)=\dot s(0)=\ddot s(0)=0$) matching the cubic B-spline's value $b_J=(4b_1+b_2)/6$ and slope $b_J'=b_2/(2h)$ at $s_J=h$, keep the B-spline on $[h,1-h]$, and treat $[1-h,1]$ by time reversal.  With $v=\sqrt{b_J}$, $a=b_J'/2$, and $\rho=s_Jb_J'/b_J$, we use constant path jerk $j=a^{3/2}/\sqrt{24(s_J-v^2/(2a))}$ up to $\ddot s=a$ followed by constant acceleration when $1<\rho\le4/3$, and $s=s_J(t/T)^n$ ($n=2/(2-\rho)$, $T=ns_J/v$) when $4/3\le\rho<2$.  Both branches give exact zero endpoint acceleration, $C^2$ junction continuity (with piecewise-continuous bounded jerk), nondecreasing $(\dot s,\ddot s)$, and $0\le\dddot s\le\Phi(\rho)v^3/s_J^2$, where $\Phi(\rho)=(\rho/2)^{3/2}/\sqrt{24(1-1/\rho)}$ for $\rho\le4/3$ and $\rho(\rho-1)/2$ otherwise.  With $M_{k,p}=\max_{[0,s_J]}|q_p^{(k)}|$, all kinematic limits hold on $[0,s_J]$ whenever
\begin{equation}\label{eq:endseg}
\begin{aligned}
  M_{1,p}v\le V_p,\qquad M_{1,p}a+M_{2,p}b_J\le A_p,\\
  M_{1,p}\Phi(\rho)\frac{v^3}{s_J^2}+3M_{2,p}va+M_{3,p}v^3\le J_p
\end{aligned}
\end{equation}
for every joint $p$; moreover, at each $s\in[0,s_J]$, $(\dot s^2,\ddot s)$ stays within the triangle with vertices $(0,0)$, $(0,a)$, $(b_J,a)$, so affine torque limits need verification only at these three vertices (checked over $[0,s_J]$ from the segment-endpoint coefficients plus an estimated interpolation-error radius).  We tighten \eqref{eq:endcap} by factor $0.83$ (targeting a $0.95$ jerk ratio) and apply a boundary margin to the first and last $30$ jerk constraints to compensate for $b\propto s^{4/3}$ interpolation overshoot.  If $\rho\notin(1,2)$, \eqref{eq:endseg}, or the vertex torque check fails after solving, the affected end cap is lowered and re-solved (at most three attempts); once $\rho\in(1,2)$ holds, global Lemma~\ref{lem:scaling} scaling provides a guaranteed fallback for \eqref{eq:endseg} and torque whenever static gravity torque lies strictly within limits; interior intervals on $[h,1-h]$ are covered by the continuous-time verification of Section~\ref{sec:disc-lim}.

\section{GPU Solver Variant Implementation Differences}\label{supp:gpu}
The GPU variant of Section~\ref{sec:exp-gpu} keeps the decision variables $b_i$, the objective \eqref{eq:dobj}, the product form $\sqrt{b_i}\,\ell_{i,p}(\bm{b})$ of the jerk constraints, and the pentadiagonal reduced Newton matrix (Lemma~\ref{lem:band}).  It differs from Algorithm~\ref{alg:ipm} in four respects: the discrete problem, the interior-point iteration, the handling of constraints between grid points, and the linear algebra.  Table~\ref{tab:gpu} summarizes the differences, and the following subsections give the details.

\begin{table}[h]
\centering
\caption{Differences between Algorithm~\ref{alg:ipm} and the GPU variant.}\label{tab:gpu}
\small
\begin{tabular}{@{}lll@{}}
\toprule
& Algorithm~\ref{alg:ipm} & GPU variant\\
\midrule
Acceleration and torque rows & node-based, opposite-sign coefficients & cell midpoints\\
End values & $b_0=b_N=0$ & $b_0=b_1$, $b_N=b_{N-1}$\\
Constraints enforced at & grid points & five points per cell (row tightening)\\
Slacks & $s_k=-c_k(\bm{x})$, iterates strictly feasible & independent, nonzero residuals allowed\\
Step length & line search on the true constraints & fraction to the boundary, no line search\\
Barrier parameter & reduced near the central path & updated at every step\\
Stopping & $\varepsilon=10^{-9}$ & relative complementarity $3\times10^{-3}$ and dense check\\
Warm start & frozen-factor pass and scaling & smoothed pointwise cap and scaling\\
Linear solver & banded Cholesky & block cyclic reduction\\
Newton-system arithmetic & double precision & single precision, then double-single\\
\bottomrule
\end{tabular}
\end{table}

\subsection{Discrete Problem}
\emph{Paths and grid.}  The recorded paths are uniform cubic B-splines in $s$.  After the constant first span is removed, each has $18$ spans, and we use $14$ cells per span, i.e., $253$ grid points or $252$ intervals of length $h$; below, $N=252$ denotes the number of intervals, as in Section~\ref{sec:disc}.  Every spline knot is a grid point.  Since $\bm{q}'''$ jumps at the knots, the jerk constraint there uses both one-sided values: the P-side takes the larger and the N-side the smaller value of $\sigma_{i,p}q'''_{i,p}$ in $c^0_{i,p}$.

\emph{Midpoint rows.}  Acceleration is evaluated at the cell midpoints $s_{i+1/2}=s_i+h/2$,
\begin{equation}\label{eq:gpumid}
  \ddot q_p(s_{i+1/2})\approx\frac{q'_p(s_{i+1/2})}{2h}\,(b_{i+1}-b_i)+\frac{q''_p(s_{i+1/2})}{2}\,(b_{i+1}+b_i),\qquad i\in\I_0,
\end{equation}
and torque likewise with $(q'_p,q''_p)$ replaced by $(\alpha_p,\beta_p)$ plus the offset $\gamma_p(s_{i+1/2})$.  These rows still couple only $b_i$ and $b_{i+1}$, and they are second-order accurate in $h$, whereas \eqref{eq:dacc} is first-order accurate.  In exchange, the two coefficients in \eqref{eq:gpumid} need not have opposite signs, so the lattice structure of Theorem~\ref{thm:lattice} is not guaranteed for this problem.

\emph{End conditions.}  Each path starts and ends with three equal control points, so $\bm{q}'=\bm{q}''=\bm{0}$ at both ends.  The joints are then at rest with zero acceleration for any finite path speed, and the joint jerk reduces to $\bm{q}'''b^{3/2}$.  Instead of $b_0=b_N=0$, we therefore set $b_0=b_1$ and $b_N=b_{N-1}$ by adding the coefficients of each end sample to those of its neighbor, and lower $B_1$ and $B_{N-1}$ to $\min_p(J_p/|q'''_p|)^{2/3}$ evaluated at the corresponding end.  This formulation applies only to paths with such ends.

\subsection{Interior-Point Iteration}
\emph{Independent slacks.}  Each constraint is written as $c_k(\bm{x})+s_k=0$ with an independent slack $s_k>0$ and residual $r_k=c_k(\bm{x})+s_k$, which need not vanish during the iteration.  With $\Delta s_k=-r_k-\nabla c_k^\T\Delta\bm{x}$, eliminating the slack and multiplier steps leaves $\bm{H}$ in \eqref{eq:H} unchanged, while \eqref{eq:g} becomes
\begin{equation}\label{eq:gpug}
  \bm{g}=\nabla T+\sum_{k=1}^K\frac{\mu+z_kr_k}{s_k}\,\nabla c_k.
\end{equation}
The iterates thus need not satisfy the constraints, which allows the constraint coefficients to change during the solve (Section~\ref{supp:gpu-tight}).

\emph{Steps.}  Each iteration takes one primal and one dual step.  Both lengths come from the fraction-to-the-boundary rule with factor $0.995$; the primal step also keeps $b_i$ from decreasing by more than $90\%$.  There is no line search.  After each step, $s_k$ is raised to $-c_k(\bm{x})$ wherever it lies below that value, and the barrier parameter is set to $\mu=\max(0.2\,\bm{s}^\T\bm{z},\,3\times10^{-5}\,T(\bm{x}))/K$.  If a pivot block is not positive definite, $\bm{H}$ is shifted by a multiple of the identity as in Section~\ref{sec:ipm}.  If the primal step length falls below $10^{-2}$ or the factorization keeps failing, slacks and multipliers are reinitialized at the current $\bm{x}$, at most three times.

\emph{Start.}  The warm start avoids serial passes.  The pointwise cap $\min\{B_i,\ \min_pA_p/|q''_{i,p}|,\ \min_p(J_p/|q'''_{i,p}|)^{2/3}\}$ is passed through a sliding minimum and then a moving average, both over $\pm8$ samples, and scaled as in Lemma~\ref{lem:scaling} with $\theta=0.9$.  To limit the numerical range, $B_i$ is capped at $100$ times the largest value of the smoothed profile.  Slacks start at $\max(-c_k(\bm{x}),10^{-2})$ and multipliers at $30\,T(\bm{x})/(Ks_k)$.

\subsection{Row Tightening Between Grid Points}\label{supp:gpu-tight}
The midpoint rows are not conservative, and grid constraints alone do not bound the trajectory between samples (Section~\ref{sec:disc-lim}).  The GPU variant therefore checks the profile that is executed, namely the cubic B-spline $b(s)$ with control points $b_i$, inside the iteration.

Once $\bm{s}^\T\bm{z}/T(\bm{x})<3\times10^{-2}$, every iteration evaluates velocity, acceleration, jerk, and torque of this spline at five equally spaced points per cell, including both cell ends.  Writing each normalized constraint as $c_k=v_k(\bm{x})+o_k-1$, where $v_k$ is its homogeneous part and $o_k$ the gravity offset (zero except for torque), we replace it by
\begin{equation}\label{eq:gpufac}
  \phi_k\,v_k(\bm{x})+o_k-1\le0,\qquad \phi_k\leftarrow\max\{1,\ \phi_k\,\rho_k/\hat v_k\},
\end{equation}
where $\phi_k\ge1$ starts at $1$, $\rho_k$ is the largest ratio of the same quantity to its limit in the adjacent cells (squared for velocity), and $\hat v_k\ge1$ is the amount by which the current iterate still violates the tightened row, so that one violation is not counted twice.  For torque, the ratio compares the homogeneous part with the margin left by gravity, as in Lemma~\ref{lem:scaling}.  A factor can also decrease again, but not below~$1$.  Because slacks are independent, changing $\phi_k$ updates the residual $r_k$ (along with the row derivatives), and no feasible restart is needed.

At each check, the profile is also scaled by $c\le1$ as in Lemma~\ref{lem:scaling}, with the ratios taken at the check points, and the scaled profile with the shortest grid time is kept.  The returned profile therefore satisfies all limits at the check points up to rounding, although no bound is claimed between them.  The solver stops when $\bm{s}^\T\bm{z}/T(\bm{x})<3\times10^{-3}$, the last factorization needed no shift, the full Newton step changes $T$ by less than $1\%$, and either $c\ge0.998$ or further checks no longer shorten the scaled profile.  At most $30$ iterations are allowed.

\subsection{GPU Implementation}
\emph{Linear algebra and precision.}  The pentadiagonal system is solved as a block-tridiagonal system with $2\times2$ blocks.  While $\bm{s}^\T\bm{z}/T(\bm{x})>10^{-2}$, parallel cyclic reduction is used and its residual is checked; afterwards, or when that check fails, cyclic reduction is used.  The Newton system is solved in single precision, while constraint values are evaluated in double-single arithmetic (pairs of single-precision numbers).

\emph{Fallbacks.}  A path that does not converge, or whose final scaling is $c<0.995$, is solved again on the GPU with the Newton system in double-single arithmetic, a slower barrier reduction (factor $0.6$ instead of $0.2$), tightening from $\bm{s}^\T\bm{z}/T(\bm{x})<0.1$, and at most $40$ iterations.  If this also fails, a strictly feasible method with line search, as in Algorithm~\ref{alg:ipm}, solves the same midpoint problem, with tightening between successive solves.  The second solve was needed for $27$ of the $22\,176$ paths when solved singly and for $131$ of the $22\,080$ paths in $345$ full batches of $64$ (excluding the $96$-path remainder); the third was needed for none and $2$ of them, respectively.  All reported times include these repeated solves.

\emph{Parallelization.}  For single paths, the rows of a problem are distributed over ten thread blocks, and three copies with different settings run concurrently: the default, one that starts tightening at $0.1$ instead of $3\times10^{-2}$, and one with barrier factor $0.3$.  The first copy to converge is used.  In batches of $64$, each problem uses one thread block and one copy.  The torque coefficients $(\bm{\alpha},\bm{\beta},\bm{\gamma})$ are computed on the GPU by recursive Newton--Euler passes, and the trajectory is sampled uniformly in time at intervals of at most $25$\,ms.  Reported times cover the whole chain from B-spline control points to samples.  TimeOpt is run from the unmodified official cuRobo code (commit \texttt{8a9a91f}).

\subsection{Scope}
The reported GPU results concern a different discrete problem from \eqref{eq:P}, solved to a looser tolerance.  The global optimality results of Section~\ref{sec:exp-cert} therefore do not carry over to them, and we report no optimality certificate for these runs.  Conversely, all CPU results in the main paper use Algorithm~\ref{alg:ipm} or the extensions of Section~\ref{supp:ext}, without midpoint rows, modified end values, or the tightening in \eqref{eq:gpufac}.

\end{document}